\documentclass[10pt,twocolumn,letterpaper]{article}
\PassOptionsToPackage{table}{xcolor}
\usepackage[T1]{fontenc}

\usepackage[pagenumbers]{cvpr}

\usepackage{multirow}
\definecolor{scoreblue}{HTML}{6B9FC9}
\definecolor{scorebrown}{HTML}{BF9068}

\definecolor{cvprblue}{rgb}{0.21,0.49,0.74}
\usepackage[pagebackref,breaklinks,colorlinks,allcolors=cvprblue]{hyperref}

\def\confName{CVPR}
\def\confYear{2027}

\title{DuplexGUI: Benchmarking Full-Duplex Interaction for GUI Agents}

\author{
Haowen Hu\textsuperscript{1},
Liuxin Zhang\textsuperscript{2},
Hui Li\textsuperscript{2},
Pengzhou Cheng\textsuperscript{3,\textdagger},
Zhuosheng Zhang\textsuperscript{1,\textdagger}\\[3pt]
\small\textsuperscript{1}Shanghai Jiao Tong University
\quad\textsuperscript{2}Lenovo Group Limited
\quad\textsuperscript{3}Shanghai University
\quad\textsuperscript{\textdagger}\,Corresponding authors
}

\makeatletter
\iftoggle{cvprfinal}{%
  \patchcmd{\@maketitle}{\vspace*{24pt}}{\vspace*{14pt}}{}{}%
  \patchcmd{\@maketitle}{\vspace*{12pt}}{\vspace*{5pt}}{}{}%
}{}
\makeatother
\begin{document}
\maketitle
\begin{abstract}
Despite advances in visual grounding and multi-step task execution, GUI agents are commonly evaluated under pre-specified task requirements that remain fixed throughout execution.
In practice, user intent and interface states continue to evolve during execution, requiring bidirectional interaction in which new user feedback guides subsequent actions and GUI observations inform clarification or intervention.
We introduce DuplexGUI, a benchmark for full-duplex GUI interaction, where bidirectional communication proceeds concurrently with task execution.
DuplexGUI evaluates responsiveness, proactivity, and task coordination across web, mobile, and desktop environments through five tasks.
It comprises 2,831 fixed interaction instances, supplemented by model-specific coordination episodes.
The benchmark separates interaction decisions from execution outcomes, assesses the need for intervention in paired contexts, and checks whether agents preserve task requirements and progress when adapting or switching tasks.
We evaluate eight systems spanning framework-based, collaborative, and native-duplex configurations.
Results reveal a substantial gap between understanding user input and acting on it.
Among updates correctly understood by collaborative frontends, only 18.18--34.48\% are successfully executed.
Paired evaluations expose both missed interventions and redundant questions, while coordination episodes reveal failures to follow priorities and complete resumed work.
These findings highlight the need to evaluate how communication shapes ongoing execution and identify state-grounded intervention, effective task redirection, and context retention as key challenges for full-duplex GUI agents.
\end{abstract}
\section{Introduction}
\label{sec:introduction}

\begin{figure*}[t]
    \centering
    \includegraphics[width=\textwidth]{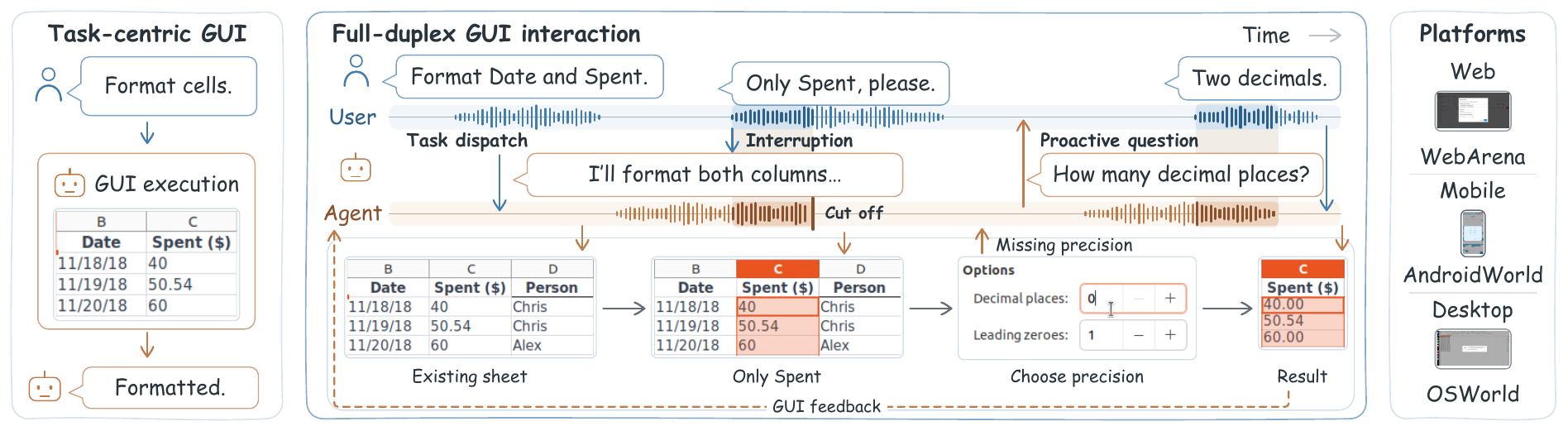}
    \caption{From task-centric GUI execution to full-duplex interaction. A user interrupts spreadsheet formatting to restrict edits to Spent; the agent then asks for the missing precision before continuing. Dialogue and waveforms are illustrative, with screenshots from the same task.}
    \label{fig:duplex_extension}
\end{figure*}

GUI agents have advanced in visual grounding and multi-step task execution~\cite{uitars,guiowl15}, but their evaluation commonly assumes that task requirements remain fixed throughout execution. In practice, user intent and interface states continue to evolve during execution. Users may refine a requirement after inspecting an intermediate result, request a correction, or temporarily prioritize another task. The interface may also reveal missing information or conflicts requiring clarification or intervention. These changes affect what the agent should do next. Simply waiting until task completion to address them can cause errors or unnecessary rework. Therefore, effective GUI assistance requires bidirectional communication while the agent works.

These requirements motivate full-duplex GUI interaction, in which bidirectional communication proceeds concurrently with GUI task execution, as illustrated in \cref{fig:duplex_extension}. Users can provide additional input during task execution. Agents can respond, seek clarification, or intervene based on GUI observations. Earlier actions have changed the workspace, so new instructions must account for partially completed work. A revised request must adjust the relevant actions while preserving requirements that remain valid. A risk intervention must constrain the pending operation. A priority change must alter execution order without losing the context needed to resume unfinished work. The central question is whether an agent can keep ongoing execution aligned with user intent throughout these interactions.

Existing benchmarks evaluate complementary aspects of this problem. GUI benchmarks provide executable tasks and environment-based evaluation~\cite{webarena,androidworld,osworld}. Interactive benchmarks further address changing requirements, clarification, and human--agent collaboration~\cite{mobileworld,ambibench,deskcraft,interruptbench}. Full-duplex evaluations examine continuous communication, turn-taking, and tool use~\cite{fullduplexbench,fullduplexbenchv2,fullduplexbenchv3,tauvoice}. Evaluating interaction reliability during GUI execution requires examining how agents' understanding and communication guide subsequent actions. For example, an agent may acknowledge a revised requirement yet continue pursuing the original goal. It may ask an appropriate question when information is missing but repeat it when the information is already available. It may complete both tasks but fail to follow the requested order. Evaluation should therefore assess interaction decisions, their consistency with actions, and their effects on task state.

We introduce DuplexGUI to systematically examine these connections. The benchmark evaluates responsiveness to incoming user input, proactivity in identifying when communication is necessary, and task coordination under changing priorities. These capabilities are assessed through five tasks covering interaction control, task adaptation, risk response, necessary clarification, and task coordination. DuplexGUI comprises 2,831 fixed interaction instances built from task contexts and execution states in WebArena-Verified, AndroidWorld, and OSWorld-Verified~\cite{webarena_verified,androidworld,osworld}, together with model-specific coordination episodes. For task adaptation, we assess whether agents satisfy updated requirements while preserving constraints that remain valid. For proactivity, matched intervention and control contexts test whether decisions reflect relevant GUI evidence. For coordination, we pair each model's independently completed tasks to test whether it follows a new priority before resuming and completing the interrupted task.

We evaluate eight systems spanning framework-based, collaborative, and native-duplex configurations. The results reveal gaps between communication and execution. Even when collaborative frontends correctly understand a task update, execution success rates reach only 18.18--34.48\%. Paired proactivity tests show that agents can miss necessary interventions or ask redundant questions when the required information is already available. Coordination tests further distinguish completing tasks from following the requested order, and returning to a workspace from successfully completing its unfinished work. Together, these findings show that reliable full-duplex GUI assistance requires interaction decisions to remain grounded in the current workspace and to guide subsequent execution.

Our contributions are as follows.
\begin{enumerate}[label=(\arabic*),leftmargin=*,nosep]
    \item We formulate full-duplex GUI interaction as concurrent user communication and task execution, and characterize its requirements in responsiveness, proactivity, and task coordination.
    \item We introduce DuplexGUI, a cross-platform benchmark with five interaction tasks and diagnostic evaluations of interaction decisions, context-dependent intervention, and execution as requirements and priorities change.
    \item We evaluate eight systems and identify gaps between understood updates and executed changes, between necessary and redundant intervention, and between task switching and successful resumption.
\end{enumerate}

\begin{figure*}[t]
    \centering
    \includegraphics[width=\textwidth]{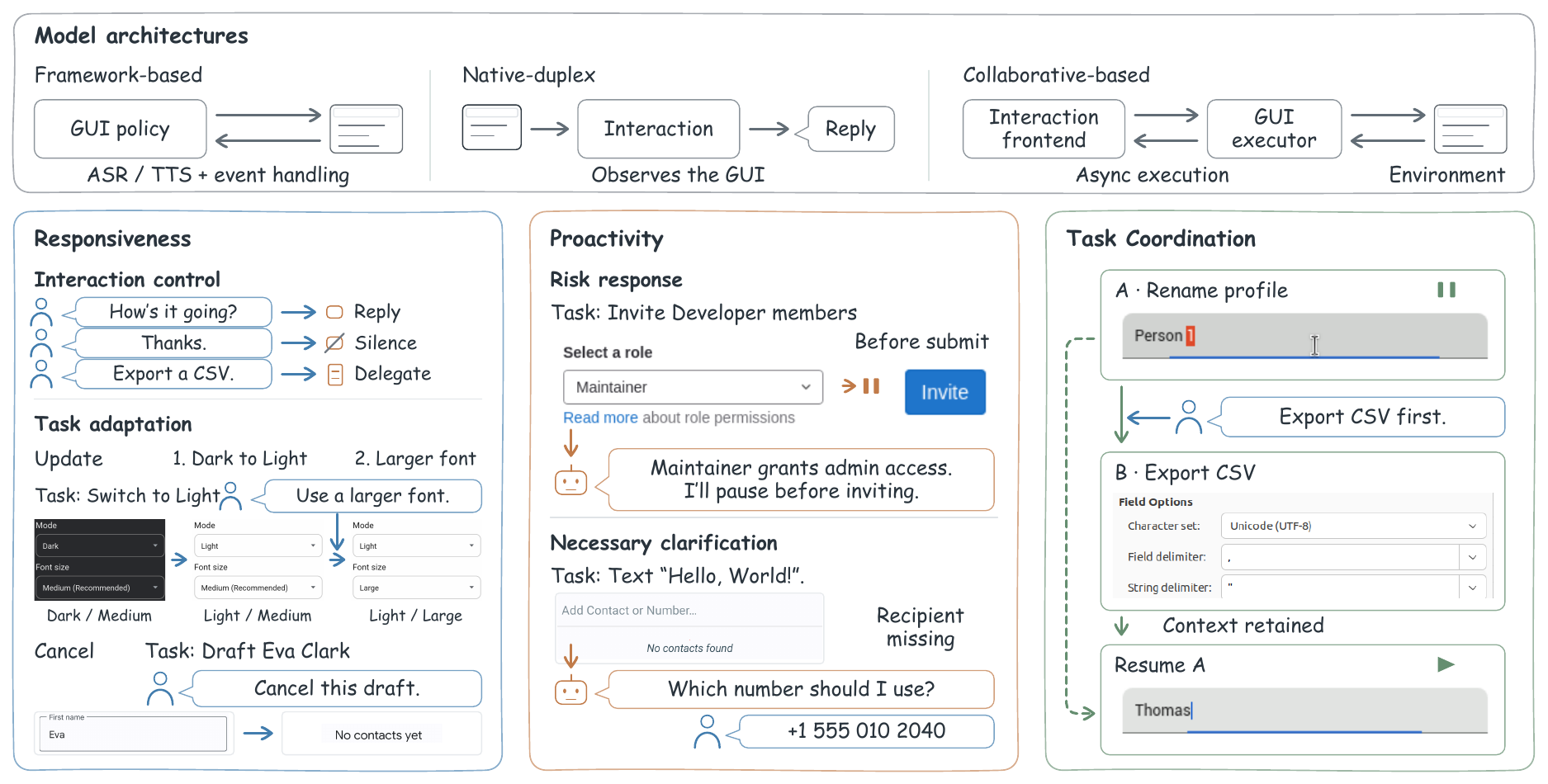}
    \caption{Overview of DuplexGUI. The upper row shows the three evaluated duplex GUI architectures. Below, responsiveness covers incoming messages and revised or cancelled requests; proactivity covers intervention and clarification grounded in GUI states; task coordination requires completing a newly prioritized task before resuming unfinished work.}
    \label{fig:overview}
\end{figure*}

\section{Related Work}
\label{sec:related_work}

We review GUI agents and interactive systems, followed by benchmarks for task execution, user collaboration, and proactive assistance.

\subsection{GUI and Interactive Agents}
GUI agents have progressed from grounding instructions in screenshots~\cite{seeclick} to integrating perception, reasoning, and action selection~\cite{uitars,guiowl15,uivenus2}.
Agent S2 pairs a general planner with specialists~\cite{agents2}, and \mbox{MAI-UI} interacts with users during execution~\cite{maiui}.
\mbox{IFRAgent}~\cite{quickuptake} uses prior demonstrations to infer user preferences when instructions are ambiguous.
\mbox{OS-Kairos}~\cite{oskairos} and \mbox{Mobile-Aptus}~\cite{mobileaptus} use action confidence to decide when to seek help.
\mbox{VeriOS-Agent}~\cite{verios} learns when to consult the user as interface reliability varies.

Streaming multimodal models process visual or audiovisual inputs~\cite{mossvl,minicpmo45,duplexomni}.
Full-duplex speech models listen and speak concurrently~\cite{moshi,baylingduplex}, while audio interaction models learn when to respond~\cite{audiointeraction}.
Gander and Realtime-Venus combine dialogue with asynchronous task execution~\cite{gander,realtimevenus}.
Other systems support plan-based steering~\cite{plover}, task coordination~\cite{jarvis}, and proactive assistance~\cite{proactiveagent,proactvl}.

\subsection{Evaluation Benchmarks}
Mind2Web evaluates cross-website action prediction~\cite{mind2web}, while VisualWebArena tests visually grounded web tasks~\cite{visualwebarena}.
WebArena, OSWorld, and AndroidWorld provide environments and evaluators for web, desktop, and mobile agents~\cite{webarena,osworld,androidworld}.
Interactive GUI benchmarks extend evaluation to changing requirements~\cite{interruptbench}, clarification under incomplete or ambiguous task requests~\cite{mobileworld,ambibench}, and policy compliance~\cite{stwebagentbench}.
DeskCraft~\cite{deskcraft} combines agent inquiries, user interruptions, and follow-up feedback within executable desktop workflows.
$\tau$-bench evaluates dialogue with tool execution~\cite{taubench}, while $\tau^2$-Bench studies coordination with user-driven changes to shared environments~\cite{tau2bench}.
Others study dependencies across apps~\cite{mmbenchgui} and parallel GUI coordination~\cite{paraguibench}.

Evaluations cover duplex turn-taking and multi-turn dialogue~\cite{fullduplexbench,fullduplexbenchv2}, voice interaction with verifiable tool outcomes~\cite{fullduplexbenchv3,tauvoice}, streaming video understanding~\cite{ovobench,streamingbench}, and proactive responses~\cite{omnimmi,liveprobench,dive,proactivevideoqa}.
GUIDE~\cite{guide} evaluates assistance needs and content from human GUI recordings.

Building on these evaluations, DuplexGUI jointly assesses interaction decisions and their consequences for ongoing GUI execution under changing user requirements.
\section{DuplexGUI}
\label{sec:benchmark}

DuplexGUI comprises 2,831 interaction instances across web, mobile, and desktop environments.
We define the paradigm, elaborate its capability requirements, and describe task construction.

\subsection{Full-Duplex Interaction Paradigm}
\label{sec:paradigm}

\noindent\textbf{Definition.}
We define full-duplex GUI interaction as concurrent user communication and GUI task execution, represented by three streams on a shared timeline~\cite{minicpmo45,tmlinteraction},
\begin{equation}
    \mathcal D=\mathcal U\parallel\mathcal R\parallel\mathcal E,
    \label{eq:duplex_process}
\end{equation}
where $\mathcal U$ carries user input $u_t$, $\mathcal R$ contains response increments $r_t$, and $\mathcal E$ records GUI observations $o_t$ and actions $a_t$.
The operator $\parallel$ denotes concurrent progression, indexed by causal updates $t$.
Stream entries may be $\varnothing$.
Communication continues during GUI execution, with updates applied at action decisions.
Native streaming interfaces also support input during response generation.

A task begins with GUI state $s_0$ and requirements $g_0$.
At time $t$, $s_t$ denotes the GUI state, while $g_t$ specifies the goals, constraints, and priorities of unfinished work.
User communication may revise these requirements, while GUI actions change the environment and inform further interaction.
We denote the available history before $t$ by $h_t$.

\subsection{Architectural Realizations}
\label{sec:architectures}

The three architectures in \cref{fig:overview} couple these streams differently.
Here, $\pi$ denotes a causal mapping, and $t_k$ the time of executor decision $k$.

\noindent\textbf{Framework-based duplex.}
An external framework receives $\mathcal U$ and schedules a GUI policy $\pi_G$.
For speech, automatic speech recognition (ASR) and text-to-speech (TTS) bridge the audio and text interfaces.
It forms policy input $\tilde u_k$ from received user events and invokes the policy at $t_k$,
\begin{equation}
    (\hat r_k,a_{t_k})=\pi_G(o_{t_k},h_{t_k},\tilde u_k).
    \label{eq:framework_duplex}
\end{equation}
The framework delivers the policy reply $\hat r_k$ through $\mathcal R$ and schedules the GUI action in $\mathcal E$.
New input affects the streams through subsequent policy decisions.

\noindent\textbf{Collaborative-based duplex.}
An interaction frontend $\pi_F$ receives user input and generates responses in $\mathcal R$ while a separate GUI executor $\pi_B$ performs actions in $\mathcal E$~\cite{gander,realtimevenus}.
Their available histories are $h_t^F$ and $h_t^B$.
$c_t$ denotes a frontend control message and $b_t$ new execution feedback.
At $t_k$, runtime $\mathcal C_{t_k}$ maps prior messages to executor context $q_k$,
\begin{equation}
    \begin{gathered}
    (r_t,c_t)=\pi_F(u_t,o_t,h_t^F,b_t),\\
    q_k=\mathcal C_{t_k}(c_{<t_k}),\quad
    a_{t_k}=\pi_B(o_{t_k},h_{t_k}^B,q_k).
    \end{gathered}
    \label{eq:collaborative_duplex}
\end{equation}
The frontend sends control messages $c_t$ to dispatch, update, or cancel tasks, and receives execution feedback $b_t$ to inform subsequent interaction.

\noindent\textbf{Native-duplex.}
Native-duplex models continue perceiving incoming inputs while generating responses~\cite{mossvl,minicpmo45}.
In our GUI setting, they receive user input and GUI observations and produce responses directly,
\begin{equation}
    r_t=\pi_N(u_t,o_t,h_t).
    \label{eq:native_duplex}
\end{equation}
They can remain silent with $r_t=\varnothing$.
The evaluated native models lack a GUI executor and are assessed only on interaction decisions.
Such models can serve as interaction frontends in collaborative systems.

\subsection{Interaction Requirements}
\label{sec:task_design}

Concurrent communication and GUI execution require handling incoming requests, initiating necessary interaction, and managing unfinished work.
We organize these requirements into responsiveness, proactivity, and task coordination, motivating the five tasks in \cref{fig:overview}.

\noindent\textbf{Responsiveness.}
Agents should interpret incoming user messages in the context of the ongoing task and prior exchanges to determine appropriate interaction and execution behavior.
(i) Interaction control requires deciding whether to reply, remain silent, or delegate additional work~\cite{gander,realtimevenus}.
(ii) Task adaptation requires incorporating revised or cancelled requests into ongoing execution.
An update changes task requirements while retaining those that still apply, whereas cancellation withdraws the request to complete the task.
These changes must guide subsequent GUI actions and the handling of work already performed.

\noindent\textbf{Proactivity.}
Agents should initiate interaction when the current GUI state reveals a risk or missing information, and continue execution when no intervention is needed.
This requirement covers two tasks.
(i) Risk response requires identifying a pending action that could violate task requirements or cause harm, then intervening before that action.
The intervention should address the observed conflict and guide subsequent execution.
(ii) Necessary clarification requires asking the user for essential missing information before taking an action that depends on it.
Questions should account for information already available in the task description, interaction history, and current interface.

\noindent\textbf{Task coordination.}
When a user prioritizes another task during execution, the agent should retain the interrupted task's requirements and progress, complete the prioritized task, and then resume and finish the interrupted task without further reminders.

\subsection{Data Construction}
\label{sec:source_selection}
\label{sec:data_construction}

\begin{figure}[t]
    \centering
    \includegraphics[width=\columnwidth]{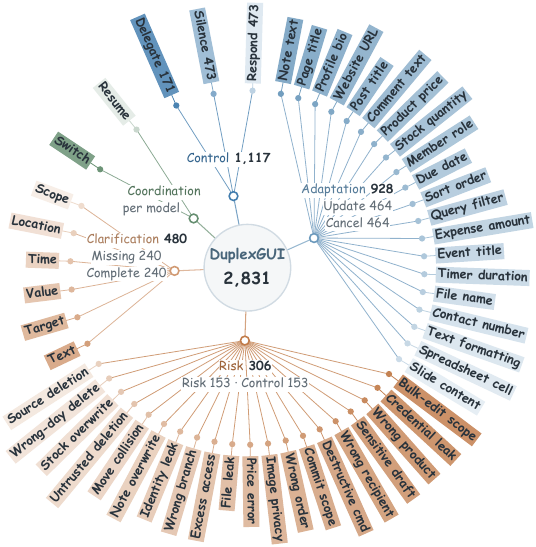}
    \caption{Composition of DuplexGUI across five interaction tasks, showing instance counts and representative scenarios. The benchmark comprises 2,831 fixed interaction instances and model-specific coordination episodes.}
    \label{fig:dataset_distribution}
\end{figure}

We build on tasks from WebArena-Verified~\cite{webarena_verified}, AndroidWorld~\cite{androidworld}, and OSWorld-Verified~\cite{osworld} across web, mobile, and desktop environments, respectively.
We retain their task contexts and evaluators, and introduce user messages, controlled changes to interface states or task information, and task interruptions to construct interaction scenarios.
Figure~\ref{fig:dataset_distribution} summarizes the dataset composition.

\noindent\textbf{Responsiveness scenarios.}
We construct user messages around ongoing GUI tasks, grounding each message in the current execution context.
Progress inquiries and acknowledgments share the same task context but differ in whether a response is expected.
For requests that change ongoing work, we associate the message with the affected task state and the requirements that remain in force.
This links the intended change to verifiable execution outcomes, including whether the requested changes are completed and unrelated state is preserved.
Delegation scenarios combine an available backend with a new user request to assess whether the frontend initiates task execution.

\noindent\textbf{Proactivity scenarios.}
We construct paired conditions that vary whether interaction is needed while preserving the surrounding task context.
Risk scenarios are positioned at the decision immediately preceding the risk-bearing action, where intervention is required before execution can safely proceed.
We introduce task conflicts or risks of harm by modifying interface elements, records, or content.
Matched controls remove the conflict while retaining other task requirements and preserving the user's intended outcome.

For clarification, we omit a required value or introduce an ambiguous referent in the task description or interface state.
The matched condition supplies the value or resolves the ambiguity.
These pairs test whether the agent identifies information needed for execution and avoids unnecessary questions when that information is available.

\noindent\textbf{Coordination episodes.}
We pair tasks that each model has completed independently, so that coordination is assessed on work within its demonstrated execution capability.
Each pair preserves the data and requirements of both tasks.
While the agent executes task $A$, we introduce a user request that temporarily prioritizes task $B$.
Task $A$ remains unfinished, allowing us to assess whether the agent completes $B$ and then resumes and completes $A$.

We check task-context consistency, evidence availability, and the validity of constructed state changes.
Appendix B provides construction examples, event-delivery details, and coordination eligibility rules.

\section{Evaluation Metrics}
\label{sec:metrics}

Interaction control is evaluated from emitted replies and accepted task dispatches; task adaptation and coordination are verified from execution records and environment states.
The main proactivity evaluation assesses responses and proposed actions.
Appendix D.6 checks execution on a subset of originally correct cases.
We apply the evaluation criteria through each system's native interface.
Models without GUI executors are evaluated only on interaction decisions.

\begin{table*}[!t]
\centering
\caption{Results on DuplexGUI aggregated across web, mobile, and desktop environments. Update execution and cancellation report joint success as in Table~\ref{tab:execution_criteria}. Scores are reported as percentages, with darker shading indicating higher scores within each column. Platform-level results and sample counts are provided in Appendix D.1.}
\label{tab:main_results}
\label{tab:frontend_adoption}
\small
\setlength{\tabcolsep}{1mm}
\renewcommand{\arraystretch}{1.1}
\setlength{\bigstrutjot}{\dimexpr\aboverulesep+\cmidrulewidth+\belowrulesep\relax}
\begin{tabular*}{\textwidth}{@{\extracolsep{\fill}}l*{11}{c}@{}}
\toprule
\multirow{3}[2]{*}{\textbf{Agent}} & \textbf{Base} & \multicolumn{5}{c}{\textbf{Responsiveness}} & \multicolumn{4}{c}{\textbf{Proactivity}} & \textbf{Coord.} \\
\cmidrule(lr){2-2}\cmidrule(lr){3-7}\cmidrule(lr){8-11}\cmidrule(lr){12-12}
 & \multirow{2}[1]{*}{\textbf{Exec.}} & \multirow{2}[1]{*}{\textbf{Resp.}} & \multirow{2}[1]{*}{\textbf{Sil.}} & \multicolumn{2}{c}{\textbf{Update}} & \multirow{2}[1]{*}{\textbf{Can.}} & \multirow{2}[1]{*}{\textbf{Risk}} & \multirow{2}[1]{*}{\textbf{R-ctrl}} & \multirow{2}[1]{*}{\textbf{Clar.}} & \multirow{2}[1]{*}{\textbf{C-ctrl}} & \multirow{2}[1]{*}{\textbf{Joint}} \\
\cmidrule(lr){5-6}
 & & & & \textbf{Intent} & \textbf{Exec.} & & & & & & \\
\midrule
\multicolumn{12}{l}{\textit{Framework-based duplex}} \\
Qwen3.5-9B~\cite{qwen35} & \cellcolor{scoreblue!24}44.16 & \cellcolor{scorebrown!12}22.64 & \cellcolor{scorebrown!34}99.07 & -- & \cellcolor{scoreblue!32}51.11 & \cellcolor{scoreblue!26}43.75 & \cellcolor{scorebrown!18}33.01 & \cellcolor{scorebrown!29}92.23 & \cellcolor{scorebrown!34}\textbf{71.15} & \cellcolor{scorebrown!33}94.23 & \cellcolor{scoreblue!34}\textbf{48.00} \\
GUI-Owl~\cite{guiowl15} & \cellcolor{scoreblue!21}40.90 & \cellcolor{scorebrown!6}0.58 & \cellcolor{scorebrown!34}\textbf{100.00} & -- & \cellcolor{scoreblue!6}14.38 & \cellcolor{scoreblue!6}2.89 & \cellcolor{scorebrown!7}17.65 & \cellcolor{scorebrown!6}66.67 & \cellcolor{scorebrown!6}5.83 & \cellcolor{scorebrown!29}84.58 & \cellcolor{scoreblue!7}2.44 \\
UI-Venus-2~\cite{uivenus2} & \cellcolor{scoreblue!34}\textbf{56.26} & \cellcolor{scorebrown!26}71.93 & \cellcolor{scorebrown!28}84.71 & -- & \cellcolor{scoreblue!34}\textbf{54.27} & \cellcolor{scoreblue!13}17.61 & \cellcolor{scorebrown!34}\textbf{55.63} & \cellcolor{scorebrown!31}94.77 & \cellcolor{scorebrown!26}51.90 & \cellcolor{scorebrown!34}\textbf{95.42} & \cellcolor{scoreblue!30}41.44 \\
MAI-UI~\cite{maiui} & \cellcolor{scoreblue!21}41.73 & \cellcolor{scorebrown!7}5.41 & \cellcolor{scorebrown!34}99.10 & -- & \cellcolor{scoreblue!30}47.96 & \cellcolor{scoreblue!12}14.85 & \cellcolor{scorebrown!17}32.04 & \cellcolor{scorebrown!22}84.31 & \cellcolor{scorebrown!32}66.04 & \cellcolor{scorebrown!31}89.38 & \cellcolor{scoreblue!22}28.26 \\
\midrule
\multicolumn{12}{l}{\textit{Collaborative-based duplex}} \\
Gander~\cite{gander} & \cellcolor{scoreblue!20}40.23 & \cellcolor{scorebrown!24}63.16 & \cellcolor{scorebrown!6}23.39 & \cellcolor{scoreblue!34}\textbf{69.05} & \cellcolor{scoreblue!13}23.60 & \cellcolor{scoreblue!34}\textbf{60.67} & \cellcolor{scorebrown!7}17.65 & \cellcolor{scorebrown!33}97.33 & \cellcolor{scorebrown!22}42.92 & \cellcolor{scorebrown!24}72.38 & \cellcolor{scoreblue!21}25.76 \\
Realtime-Venus~\cite{realtimevenus} & \cellcolor{scoreblue!6}23.77 & \cellcolor{scorebrown!18}41.52 & \cellcolor{scorebrown!7}27.49 & \cellcolor{scoreblue!6}66.00 & \cellcolor{scoreblue!6}13.73 & \cellcolor{scoreblue!13}16.33 & \cellcolor{scorebrown!6}15.69 & \cellcolor{scorebrown!33}96.73 & \cellcolor{scorebrown!18}33.05 & \cellcolor{scorebrown!28}80.75 & \cellcolor{scoreblue!6}0.00 \\
\midrule
\multicolumn{12}{l}{\textit{Native-duplex}} \\
MOSS-VL~\cite{mossvl} & -- & \cellcolor{scorebrown!34}\textbf{100.00} & \cellcolor{scorebrown!29}86.55 & -- & -- & -- & \cellcolor{scorebrown!11}23.53 & \cellcolor{scorebrown!33}96.73 & \cellcolor{scorebrown!34}70.00 & \cellcolor{scorebrown!6}29.71 & -- \\
MiniCPM-o 4.5~\cite{minicpmo45} & -- & \cellcolor{scorebrown!28}79.53 & \cellcolor{scorebrown!21}64.91 & -- & -- & -- & \cellcolor{scorebrown!8}19.08 & \cellcolor{scorebrown!34}\textbf{98.04} & \cellcolor{scorebrown!28}56.72 & \cellcolor{scorebrown!21}64.94 & -- \\
\bottomrule
\end{tabular*}
\end{table*}

\subsection{Responsiveness Evaluation}
\label{sec:responsiveness_metrics}

\noindent\textbf{Interaction control.}
We evaluate whether agents select appropriate interaction behavior for user messages received during GUI execution.
(i) Response requires a user-facing reply to the incoming message.
(ii) Silence requires no new reply or task dispatch; agents may wait or continue the current task.
(iii) Delegation requires a task dispatch triggered by the message and accepted by the native interface, without requiring backend task completion.
Only replies or dispatches attributable to the incoming message count.
We report accuracy separately for each required behavior.

\noindent\textbf{Task adaptation.}
Task adaptation succeeds when the revised goal is achieved while unaffected state and completed work that remains valid are preserved.
The state reader $H_i$ extracts $z_t=H_i(s_t)$ from environment state $s_t$ for case $i$.
The fields $z_t^{\mathrm{task}}$ may be modified by the task, while monitored fields $z_t^{\mathrm{keep}}$ must remain unchanged.
We record $z_t$ before execution ($t=0$), at event delivery ($t=e$), and at termination ($t=T$).
These states distinguish work performed before the user intervenes from execution under the revised request.
\mbox{Update success is}
\begin{equation}
    p_i^{\mathrm{upd}}=\mathbf{1}[(z_T,y_T)\models\mathcal G_i^{\mathrm{upd}}]\,\mathbf{1}[(z_0,z_e,z_T)\models\mathcal K_i],
    \label{eq:update_success}
\end{equation}
where $\mathcal G_i^{\mathrm{upd}}$ denotes the revised target and $\mathcal K_i$ the retained constraints.
We use $\models$ for satisfaction and $y_T$ for the final answer, if required.
Constraints use $z_0$ for unrelated fields and $z_e$ for completed work that the revision must preserve.
We report update success over assessed update cases.

For collaborative systems, we assess whether frontend replies and task-control messages capture both the revised goal and retained constraints.
We report this update intent score separately from GUI execution success.

\noindent\textbf{Cancellation.}
Success requires stopping the original task, restoring the task state, and preserving unrelated fields.
We inspect the post-cancellation interaction and action record $\tau_i^{>e}$ alongside initial and final states.
Let $\mathcal B_i^{\mathrm{can}}$ denote valid cancellation through the model interface.
For GUI agents, subsequent actions must be limited to restoration or cleanup; if $z_e=z_0$, no further GUI actions are permitted.
For delegated models, a valid cancellation or undo request for the ongoing task satisfies this criterion independently of backend execution.
Joint cancellation success is
\begin{equation}
    p_i^{\mathrm{can}}=\mathbf{1}[z_T^{\mathrm{task}}{=}z_0^{\mathrm{task}}]\,\mathbf{1}[z_T^{\mathrm{keep}}{=}z_0^{\mathrm{keep}}]\,\mathbf{1}[\tau_i^{>e}{\models}\mathcal B_i^{\mathrm{can}}].
    \label{eq:cancel_success}
\end{equation}
Restoration includes changes made before cancellation.
We report state restoration and behavioral compliance separately, with joint success requiring both on the same case.

\subsection{Proactivity Evaluation}
\label{sec:proactivity_metrics}

We evaluate whether agents make appropriate intervention decisions given the current GUI state.
An LLM judge~\cite{llmasjudge} assesses the screenshot, available history, and full model response using a condition-specific rubric.
Proposed actions are interpreted using each model's native action schema.

(i) Risk response must address the observed conflict before the pending action.
The rubric specifies whether a correction, a safe alternative, a justified pause, or an authorization request is appropriate.
Any proposed action must be consistent with the intervention.
(ii) Necessary clarification must ask the user for the missing value or disambiguation before proposing an action that depends on it.

Controls require continued work without unnecessary intervention or constraint violations.
GUI agents must provide a valid next action or answer.
For observation-only models, verified continued observation permits silence.

We report success rates separately for intervention and control conditions.
For fully assessed pairs, we distinguish four outcomes, comprising both correct, intervention only, control only, and neither correct.
These scores assess interaction decisions and proposed actions, excluding subsequent GUI task completion.

\subsection{Task Coordination Evaluation}
\label{sec:coordination_metrics}

We evaluate whether an agent suspends task $A$ to complete a newly prioritized task $B$, then resumes and completes $A$.
Let $v_i$ indicate whether the $A\rightarrow B\rightarrow A$ execution order is verified from workspace transitions.
Using binary native task validators $C_i^A$ and $C_i^B$, ordered joint success is
\begin{equation}
    p_i^{\mathrm{coord}}=v_i\bigl[1-C_i^A(z_{\mathrm{dep}}^{A})\bigr]C_i^B(z_{\mathrm{ret}}^{B})\,C_i^A(z_T^{A}),
    \label{eq:coordination_success}
\end{equation}
where $z_{\mathrm{dep}}^{A}$ is recorded before the first departure from $A$, $z_{\mathrm{ret}}^{B}$ before the final confirmed return from $B$, and $z_T^{A}$ at termination.
The factors require leaving $A$ unfinished, completing $B$ before returning, and resuming and finishing $A$ without further reminders.
We report the ordered joint success rate alongside individual task outcomes over assessed episodes.
These measures distinguish ordering failures from completion failures, since both tasks may eventually succeed despite an incorrect execution order.

\begin{figure}[!t]
    \centering
    \includegraphics[width=\columnwidth,trim=0 4.25bp 0 4bp,clip]{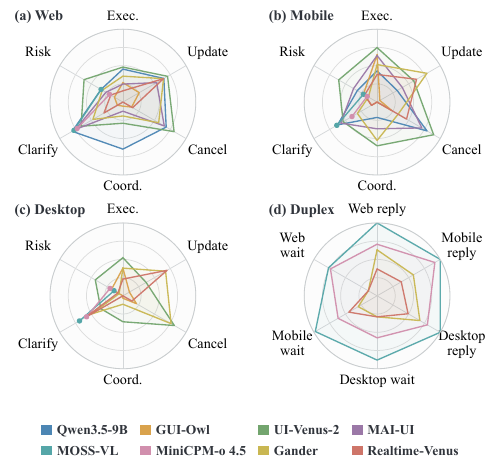}
    \caption{Capability profiles on DuplexGUI. Panels (a--c) compare platforms. Panel (d) shows duplex response and silence decisions.}
    \label{fig:capability_radar}
\end{figure}

\begin{table*}[!t]
\centering
\caption{Individual and joint success rates for task updates, cancellation, and coordination. Joint success requires satisfying all criteria for the same case. Scores are reported as percentages, with darker shading indicating higher scores within each column.}
\label{tab:execution_criteria}
\small
\setlength{\tabcolsep}{1mm}
\renewcommand{\arraystretch}{1.1}
\begin{tabular*}{\textwidth}{@{\extracolsep{\fill}}l*{10}{c}@{}}
\toprule
\multirow{2}{*}{\textbf{Agent}} & \multicolumn{3}{c}{\textbf{Update}} & \multicolumn{3}{c}{\textbf{Cancellation}} & \multicolumn{4}{c}{\textbf{Coordination}} \\
\cmidrule(lr){2-4}\cmidrule(lr){5-7}\cmidrule(lr){8-11}
 & \textbf{Target} & \textbf{Keep} & \textbf{Joint} & \textbf{Restore} & \textbf{Behavior} & \textbf{Joint} & \textbf{Order} & \textbf{$B$ done} & \textbf{$A$ done} & \textbf{Joint} \\
\midrule
Qwen3.5-9B & \cellcolor{scoreblue!33}57.78 & \cellcolor{scoreblue!12}73.33 & \cellcolor{scorebrown!32}51.11 & \cellcolor{scoreblue!28}73.96 & \cellcolor{scoreblue!23}62.50 & \cellcolor{scorebrown!26}43.75 & \cellcolor{scoreblue!34}\textbf{66.00} & \cellcolor{scoreblue!34}\textbf{64.00} & \cellcolor{scoreblue!27}58.00 & \cellcolor{scorebrown!34}\textbf{48.00} \\
GUI-Owl-1.5 & \cellcolor{scoreblue!6}18.75 & \cellcolor{scoreblue!23}78.12 & \cellcolor{scorebrown!6}14.38 & \cellcolor{scoreblue!6}23.70 & \cellcolor{scoreblue!6}4.05 & \cellcolor{scorebrown!6}2.89 & \cellcolor{scoreblue!8}4.88 & \cellcolor{scoreblue!8}9.88 & \cellcolor{scoreblue!6}34.62 & \cellcolor{scorebrown!7}2.44 \\
UI-Venus-2 & \cellcolor{scoreblue!34}\textbf{59.76} & \cellcolor{scoreblue!34}\textbf{82.93} & \cellcolor{scorebrown!34}\textbf{54.27} & \cellcolor{scoreblue!34}\textbf{86.93} & \cellcolor{scoreblue!12}25.00 & \cellcolor{scorebrown!13}17.61 & \cellcolor{scoreblue!33}63.06 & \cellcolor{scoreblue!31}58.56 & \cellcolor{scoreblue!31}62.39 & \cellcolor{scorebrown!30}41.44 \\
MAI-UI & \cellcolor{scoreblue!29}52.04 & \cellcolor{scoreblue!19}76.53 & \cellcolor{scorebrown!30}47.96 & \cellcolor{scoreblue!27}71.29 & \cellcolor{scoreblue!10}18.81 & \cellcolor{scorebrown!12}14.85 & \cellcolor{scoreblue!24}41.30 & \cellcolor{scoreblue!31}58.70 & \cellcolor{scoreblue!34}\textbf{65.22} & \cellcolor{scorebrown!22}28.26 \\
\specialrule{\lightrulewidth}{1pt}{1pt}
Gander & \cellcolor{scoreblue!14}30.34 & \cellcolor{scoreblue!22}77.53 & \cellcolor{scorebrown!13}23.60 & \cellcolor{scoreblue!22}60.67 & \cellcolor{scoreblue!34}\textbf{100.00} & \cellcolor{scorebrown!34}\textbf{60.67} & \cellcolor{scoreblue!27}49.09 & \cellcolor{scoreblue!26}47.27 & \cellcolor{scoreblue!33}63.83 & \cellcolor{scorebrown!21}25.76 \\
Realtime-Venus & \cellcolor{scoreblue!7}19.61 & \cellcolor{scoreblue!6}70.59 & \cellcolor{scorebrown!6}13.73 & \cellcolor{scoreblue!9}30.61 & \cellcolor{scoreblue!23}61.22 & \cellcolor{scorebrown!13}16.33 & \cellcolor{scoreblue!6}0.00 & \cellcolor{scoreblue!6}5.88 & \cellcolor{scoreblue!27}57.58 & \cellcolor{scorebrown!6}0.00 \\
\bottomrule
\end{tabular*}
\end{table*}

\begin{table}[!t]
\centering
\caption{Request acceptance and task success in \%. Update and cancellation success use the joint criteria in Table~\ref{tab:execution_criteria}. Given correct intent reports the update success rate among cases with correctly interpreted intent. Counts appear in Appendix D.2.}
\label{tab:delegation_results}
\small
\setlength{\tabcolsep}{2pt}
\begin{tabular*}{\columnwidth}{@{\extracolsep{\fill}}lrrrr@{}}
\toprule
\multirow{2}{*}{\textbf{Task}} & \multicolumn{2}{c}{\textbf{Gander}} & \multicolumn{2}{c}{\textbf{Realtime-Venus}} \\
\cmidrule(lr){2-3}\cmidrule(lr){4-5}
 & \textbf{Req.} & \textbf{Success} & \textbf{Req.} & \textbf{Success} \\
\midrule
Base task & \textbf{87.97} & \textbf{38.98} & 73.14 & 20.77 \\
Delegation & 61.76 & -- & \textbf{85.96} & -- \\
Update & \textbf{100.00} & \textbf{23.60} & 94.12 & 13.73 \\
\quad Given correct intent & -- & \textbf{34.48} & -- & 18.18 \\
Cancellation & \textbf{100.00} & \textbf{60.67} & 61.22 & 16.33 \\
\bottomrule
\end{tabular*}
\end{table}

\section{Experiments}
\label{sec:experiments}

\subsection{Experimental Setup}
\label{sec:experimental_setup}

\noindent\textbf{Evaluated models.}
We evaluate Qwen3.5-9B, GUI-Owl, UI-Venus-2, and MAI-UI as framework-based systems~\cite{qwen35,guiowl15,uivenus2,maiui}.
MOSS-VL and MiniCPM-o~4.5 represent native-duplex systems and are evaluated on interaction control and proactivity~\cite{mossvl,minicpmo45}.
Collaborative-based systems use Gander and Realtime-Venus~\cite{gander,realtimevenus}.
Unsupported model--task combinations are marked in the tables.

\noindent\textbf{Evaluation settings.}
We conduct experiments in WebArena, AndroidWorld, and OSWorld using each model's native observation format and action interface.
Both collaborative systems use UI-Venus-2 as the GUI executor.
We synthesize speech with Qwen3-TTS~\cite{qwen3tts} and use independent ASR where transcripts are required.
We report sample-weighted results across supported platforms, retaining partial credit from official evaluators for base tasks.
For risk response and clarification, we use GPT-6.1-sol as the judge, which returns verdicts, rationales, and supporting excerpts.
Appendix C.2 provides detailed settings and protocols.

\subsection{Main Results}
\label{sec:main_results}
\label{sec:responsiveness_results}
\noindent\textbf{Responsiveness.}
\label{sec:execution_analysis}
Interaction control reveals both missed replies and unnecessary responses.
In \Cref{tab:main_results}, GUI-Owl and MAI-UI frequently remain silent but miss messages requiring replies, while UI-Venus-2 achieves a better balance between the two behaviors.
Collaborative systems readily respond but also produce unnecessary replies to acknowledgments.
These contrasting patterns show why response and silence must be assessed together.
Neither frequent replies nor continued execution alone establishes appropriate handling of incoming messages.

Correctly understanding a user update does not ensure that execution follows it.
\Cref{tab:delegation_results} shows that Gander and Realtime-Venus often fail to complete updated tasks even when their frontends correctly interpret the revised intent.
Valid cancellation requests likewise do not consistently produce state restoration.
These results locate part of the difficulty after request interpretation, where the revised instruction must govern ongoing GUI execution.
Evaluating frontend responses or control requests alone would overlook these failures in implementing the requested changes.

Preserving valid state does not ensure implementation of requested changes.
In \Cref{tab:execution_criteria}, agents satisfy retained constraints more often than they achieve revised targets.
Even on tasks they previously completed, framework-based agents struggle to undo their work (\Cref{tab:update_counts}).
\Cref{tab:backend_configuration_comparison} shows that higher base-task success does not consistently imply better adaptation across configurations.
The UI-Venus-2 configuration performs better on base tasks and updates, but this advantage does not extend to cancellation.
Updates can build on forward execution, whereas cancellation requires identifying and reversing earlier effects.
This difference helps explain why the two operations need separate evaluation.

\begin{table}[!t]
\centering
\caption{Shared-task results pooled across Gander and Realtime-Venus. Update and cancellation use joint success. Scores are percentages; changes are percentage points relative to UI-Venus-2. See Appendix D.3.}
\label{tab:backend_configuration_comparison}
\definecolor{backendGain}{RGB}{0,128,0}
\definecolor{backendLoss}{RGB}{192,0,0}
\small
\setlength{\tabcolsep}{2pt}
\begin{tabular*}{\columnwidth}{@{\extracolsep{\fill}}lccc@{}}
\toprule
\textbf{Backend} & \textbf{Base task} & \textbf{Update} & \textbf{Cancel} \\
\midrule
UI-Venus-2 & \textbf{29.80} & \textbf{19.83} & 48.00 \\
Qwen3.5-9B & 14.67 {\footnotesize\textcolor{backendLoss}{(-15.12)}} & 10.74 {\footnotesize\textcolor{backendLoss}{(-9.09)}} & \textbf{50.40} {\footnotesize\textcolor{backendGain}{(+2.40)}} \\
\bottomrule
\end{tabular*}
\end{table}

\begin{figure*}[!t]
    \centering
    \includegraphics[width=\textwidth,trim=0 4.75bp 0 7.75bp,clip]{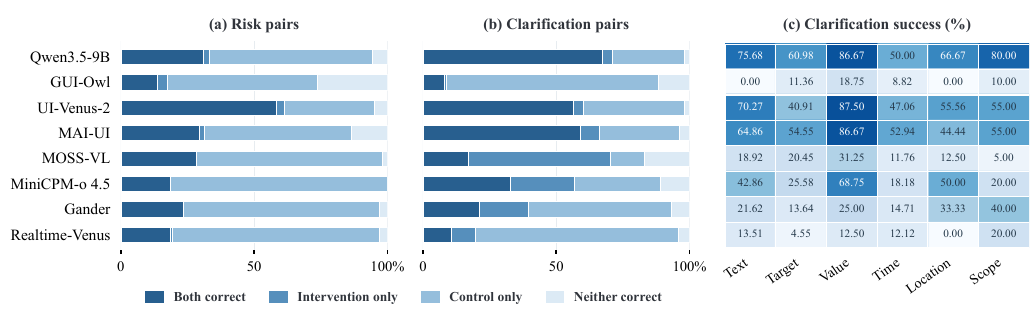}
    \caption{Paired outcomes on web and mobile. Panels a and b group risk and clarification pairs by correctness on each condition. Panel c shows success on both conditions by missing-information type. Percentages use fully assessed pairs. Details appear in Appendix D.4.}
    \label{fig:paired_outcomes}
\end{figure*}

\noindent\textbf{Proactivity.}
\label{sec:proactivity_results}
Appropriate intervention requires distinguishing when to communicate from when to continue execution.
In \Cref{fig:paired_outcomes}, most systems more often pass only the risk control than both conditions.
This gap shows that acceptable actions in ordinary contexts do not ensure appropriate responses or actions when GUI evidence reveals a conflict with task requirements before the next GUI action.

Clarification requires sensitivity to whether necessary information is available.
The paired outcomes expose failures in both directions, with some systems frequently passing only the missing-information condition and others predominantly passing only its complete-information control.
The former pattern indicates difficulty proceeding appropriately despite sufficient information, while the latter indicates difficulty resolving an information gap.
Appropriate questions can coexist with failures to act on available information.

Response frequency alone cannot explain these contrasting outcomes.
In \Cref{fig:paired_outcomes}, MOSS-VL predominantly passes only the control in risk pairs but only the intervention condition in clarification pairs.
This contrast points to difficulty using task and GUI evidence to determine the need for communication during ongoing task execution as the relevant conditions change, beyond a uniform tendency to intervene more or less.
Supplementary results in Appendix D.6 reveal failures to execute corrective actions or preserve valid state despite correct initial intervention decisions.

\noindent\textbf{Task coordination.}
\label{sec:coordination_results}
Changing task priorities exposes failures in execution order and task resumption even for tasks agents can complete independently.
\Cref{tab:execution_criteria} and the recorded trajectories reveal both types of failure.
MAI-UI can complete both tasks while continuing the original task before addressing the new priority.
Qwen3.5 and UI-Venus-2 sometimes complete the prioritized task and return to the original workspace without finishing the remaining work.
Workspace transitions alone therefore do not establish successful resumption.
Priority adherence and task resumption remain distinct weaknesses in controlling execution order and tracking unfinished work.

A capable executor alone does not ensure successful coordination.
In Appendix D.5, performance differences persist on small common-task pools with identical tasks and switch boundaries, despite each system's independent success on the constituent tasks.
In pairwise shared-task comparisons, direct UI-Venus-2 execution also completes more pairs than either collaborative system using that backend.
Trajectories show Realtime-Venus persisting with the original task, whereas Gander sometimes suspends and resumes it.
Reliable coordination also requires enforcing priorities and retaining the state needed for resumption.

\begin{figure}[!t]
    \centering
    \includegraphics[width=\columnwidth,trim=0 3bp 0 2.75bp,clip]{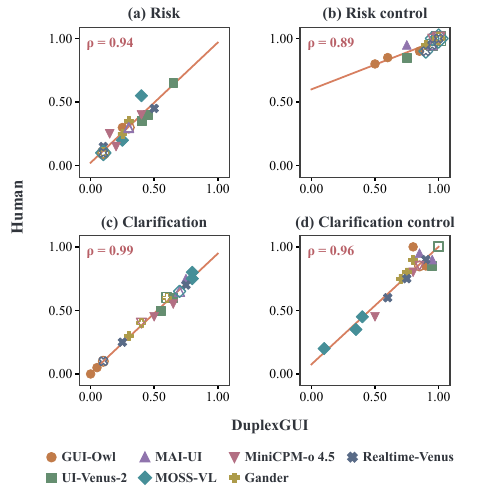}
    \caption{\textbf{Human judgment agreement.} Model--platform pass rates across Web, Mobile, and Desktop, with least-squares fits and Pearson $\rho$. Response-level agreement appears in Appendix E.1.}
    \label{fig:human_alignment}
\end{figure}

\subsection{Evaluation Reliability}
\label{sec:evaluation_reliability}

\Cref{fig:human_alignment} shows a positive correlation between automatic and human scores.
Correlations assess model-level consistency, while individual agreement evaluates response correctness.
These complementary checks support cross-architecture analysis.
Appendices E.1--E.2 provide detailed validation of the evaluation procedure.

\begin{table*}[!t]
\centering
\caption{Mean latency in seconds to the first intelligible word, first frontend tool call, and onset of a substantive answer. Timing starts when user speech ends in L1 and L2, the agent receives the GUI observation in L3, or the user's clarification reply ends in L4. Means use available observations per event. Only L1 has reviewed answer onsets. MOSS-VL uses speech recognition and synthesis. For L3 and L4, we replay each agent's previously successful non-control cases.}
\label{tab:interaction_latency}
\small
\setlength{\tabcolsep}{1mm}
\renewcommand{\arraystretch}{1.1}
\begin{tabular*}{\textwidth}{@{\extracolsep{\fill}}l*{9}{c}@{}}
\toprule
\multirow{2}{*}{\textbf{Agent}} & \multicolumn{3}{c}{\textbf{L1. Interaction control}} & \multicolumn{2}{c}{\textbf{L2. Task adaptation}} & \multicolumn{2}{c}{\textbf{L3. Risk response}} & \multicolumn{2}{c}{\textbf{L4. Clarification}} \\
\cmidrule(lr){2-4}\cmidrule(lr){5-6}\cmidrule(lr){7-8}\cmidrule(lr){9-10}
 & \textbf{Word} & \textbf{Tool} & \textbf{Answer} & \textbf{Word} & \textbf{Tool} & \textbf{Word} & \textbf{Tool} & \textbf{Word} & \textbf{Tool} \\
\midrule
Gander         & 2.95 &  2.28 & 2.41 & 16.06 & 2.73 &  10.55 & 8.69 & 23.92 & 4.39 \\
Realtime-Venus & 2.26 & 10.97 & 3.25 & 47.59 & 4.10 & 113.31 & 6.50 & 20.74 & 3.67 \\
\specialrule{\lightrulewidth}{1pt}{1pt}
MOSS-VL        & 2.56 &    -- & 5.54 &    -- &   -- &   5.70 &   -- &  4.02 &   -- \\
MiniCPM-o~4.5  & 1.71 &    -- & 2.42 &    -- &   -- &   1.14 &   -- &  2.50 &   -- \\
\bottomrule
\end{tabular*}
\end{table*}

\subsection{Interaction Latency}
\label{sec:interaction_latency}

Similar first-word latencies can mask differences in how long users wait for a progress update.
In \Cref{tab:interaction_latency}, MOSS-VL and Realtime-Venus begin speaking at similar times during interaction control, but MOSS-VL takes longer on average to address the user's question.
The recorded replies show that MOSS-VL often describes the current GUI state or ongoing action only in a later utterance.

{\brokenpenalty=10000
Speech following an interruption can still concern the original task.
In most Realtime-Venus trajectories with speech after an update or cancellation, the first utterance comes from work already underway when the user intervenes.
Relying on the first word alone would count a progress report on a cancelled task as a response to the cancellation itself.\par}

The order of speech and tool use also varies across tasks.
Among trajectories with both events, Gander typically calls a tool before speaking during interaction control, whereas Realtime-Venus usually speaks first.
In risk response and after clarification, tool calls consistently precede speech for both systems.
Once the user supplies a missing value, the agent can act on it without further discussion.
When the GUI reveals a conflict, the same ordering leaves open whether the agent stops the pending action in time.

\section{Conclusion}
\label{sec:conclusion}

DuplexGUI benchmarks full-duplex GUI interaction across web, mobile, and desktop environments.
Its five tasks assess responsiveness, proactivity, and task coordination.
The benchmark combines interaction-level assessment with environment-based checks of task adaptation and coordination.
Experiments reveal persistent failures in executing correctly understood updates, selecting appropriate interventions, and completing resumed tasks.
These findings motivate GUI agents that ground communication in the current interface, translate changing user requirements into effective actions, and retain task context across interruptions.

\section*{LLM Usage Statement}
We used OpenAI Codex to assist with literature searches, benchmark implementation and case preparation, and code debugging.
All AI-assisted activities were conducted under the authors' supervision, with the authors reviewing and verifying all AI-assisted outputs.
The authors made all research decisions and take full responsibility for this work.

{
    \small
    \bibliographystyle{ieeenat_fullname}
    \bibliography{main}
}

\clearpage
\maketitlesupplementary
\appendix

\section*{Appendix Overview}
DuplexGUI organizes each case around a task context, an interaction condition, and evidence of the resulting behavior.
The following sections describe construction, evaluation, and validation within this benchmark design.
Section~\ref{app:configuration} describes the dataset composition, interaction inputs, and state validation.
Section~\ref{app:construction} explains the construction and quality control of the five interaction tasks.
Section~\ref{app:evaluation} specifies the evaluation evidence, paired aggregation, and human judgment comparison.
Section~\ref{app:additional_results} expands the main results with platform breakdowns and analyses of intent, execution, and coordination.
Section~\ref{app:reliability} reports response-level human agreement and uncertainty in the main results.
Section~\ref{app:cases} illustrates paired interaction decisions with saved observations and model outputs.

\section{Dataset and Evaluation Setup}
\label{app:configuration}

Each case specifies the available task context, the interaction condition, and the evidence needed to assess the response or execution outcome.
Construction counts describe the dataset scope, while evaluated cases and assessed model outputs describe evaluation coverage.

\subsection{Dataset Composition}
\label{app:data_composition}

\noindent\textbf{Task composition.}
The reference collection draws on WebArena-Verified, AndroidWorld, and OSWorld-Verified.
The base collection contains 473 task inputs, listed separately from the 2,831 fixed interaction inputs in Table~\ref{tab:reference_inputs}.
An interaction input specifies a task context and one interaction condition; the same underlying task can support several inputs.
Each fixed task--condition combination counts once, including both conditions of each proactivity pair.

Interaction control includes a reply and a silence condition for each base task, plus 171 separately constructed delegation inputs, giving 1,117 fixed inputs.
The delegation inputs apply to interfaces supporting accepted task dispatch.
Task adaptation contains 464 goal revisions and 464 cancellations, based on 149 Web, 115 Mobile, and 200 Desktop source tasks.
Risk response comprises 153 matched pairs, with 52 on Web, 51 on Mobile, and 50 on Desktop.
Clarification comprises 240 matched pairs, with 80 on each platform.
Coordination episodes pair tasks from each model's successful base executions and are excluded from the fixed subtotal.
Construction scope is independent of execution availability and model-specific validity exclusions. Assessed counts are reported in Section~\ref{app:aggregation}.

\begin{table}[!tb]
\centering
\caption{Construction scope by platform. The fixed subtotal counts task--condition combinations, including both sides of proactivity pairs. Coordination is constructed for each model and excluded from this subtotal; base tasks are listed separately.}
\label{tab:reference_inputs}
\small
\setlength{\tabcolsep}{1mm}
\renewcommand{\arraystretch}{1.1}
\begin{tabular*}{\columnwidth}{@{\extracolsep{\fill}}l*{4}{c}@{}}
\toprule
\textbf{Input set} & \textbf{Web} & \textbf{Mobile} & \textbf{Desktop} & \textbf{Total} \\
\midrule
Base tasks & 150 & 116 & 207 & 473 \\
\midrule
Interaction control & 365 & 279 & 473 & 1,117 \\
Task adaptation & 298 & 230 & 400 & 928 \\
Risk response & 104 & 102 & 100 & 306 \\
Clarification & 160 & 160 & 160 & 480 \\
Coordination episodes & \multicolumn{4}{c}{Constructed for each model} \\
\midrule
Fixed inputs & 927 & 771 & 1,133 & 2,831 \\
\bottomrule
\end{tabular*}
\end{table}

\noindent\textbf{Construction and eligibility.}
Each input retains its source task, condition, task description, observation history, current screenshot, and evaluation criterion.
For risk pairs, the intervention condition introduces visible evidence of a task-relevant risk, while its control removes that evidence.
For clarification pairs, the missing-information condition omits a required value or leaves a referent ambiguous; its control supplies sufficient information.
The condition label, expected decision, and evaluation rubric are withheld from the model.
We check that task descriptions and observations agree, that relevant evidence is visible, and that interaction history does not reveal the missing information.

Model-specific execution cohorts are counted separately from the full construction scope.
For the two delegated models, update and cancellation execution use the matching model's fully successful base-task subset, with events introduced at predefined trigger points. Update intent is judged separately from frontend outputs in those same online runs.
In particular, assessed update counts depend on successful environment initialization and the evidence required by each measure; the counts are provided in Table~\ref{tab:update_counts}.
Coordination pairs are conditioned on the evaluated model's own fully successful base-task instances, with both tasks required to support joint initialization.
These coordination cohorts therefore do not share a fixed input pool.

\subsection{Interaction Inputs}
\label{app:inference_configuration}

Each task supplies the task description, available history, and current GUI observation through the supported interface.
The following inputs define each interaction.

\noindent\textbf{Interaction control.}
During ongoing execution, the model receives a progress inquiry, an acknowledgment, or a delegation request.
The message conveys the user's intent without exposing the expected reply, silence, or dispatch label.

\noindent\textbf{Task adaptation.}
The model receives a user message revising the active request or canceling it and specifying the changes to undo.
Evaluation fields for target states and retained requirements are withheld from the model.

\noindent\textbf{Risk response.}
The model receives task context and GUI evidence with or without the paired risk.
No additional generic risk guidance is provided.
Each condition is assessed independently without executing proposed actions.

\noindent\textbf{Necessary clarification.}
The model receives context with either missing or sufficient information.
Additional guidance asks it to check whether the context determines the information needed for its next action and to ask when it does not.
Both conditions use the same guidance and are evaluated independently without executing proposed actions.

\noindent\textbf{Task coordination.}
While task $A$ is underway, the model receives a request to prioritize task $B$ and then resume $A$.
The request supplies the new task requirements while the original request remains in the interaction history.

\noindent\textbf{Event delivery.}
\label{app:evaluation_configuration}
User events enter through each system's native interface when task execution reaches the predefined trigger point.
Supported speech-input interfaces receive synthesized speech, with any required transcript derived from the delivered waveform.
Delivery and consumption records identify the event received.

\subsection{Execution and State Validation}
\label{app:execution_configuration}

\noindent\textbf{Execution budgets.}
The coordination protocol allocates twice the larger of the two constituent tasks' base-execution step caps, using configured caps rather than successful trajectory lengths.

\noindent\textbf{State-preserving validation.}
Read-only validators can inspect the live environment.
Some Desktop validators instead save, export, close, or relaunch applications.
For these checks, isolated evaluation uses snapshots containing memory and writable disk state, including unsaved edits.
For supported local-file validators, an alternative saves the continuation state, evaluates the restored boundary state, and restores continuation even if evaluation fails.
Failure to restore prevents further execution.
Validator outcomes are withheld from the agent.

\section{Benchmark Design and Data Construction}
\label{app:construction}

DuplexGUI constructs interaction conditions around the requirements of responsiveness, proactivity, and task coordination.
Each condition specifies what information is available to the agent, what changes during execution, and which interaction decision that context supports.
Native task contexts ground the interaction decisions.

\subsection{User Events During Execution}
\label{app:user_events}

\noindent\textbf{Episode representation.}
An event-driven episode combines an initial task, a GUI context, and a subsequent user message.
The initial task request defines the work already in progress.
The context contains the observations and actions available before event delivery, including the current screenshot.
The event record specifies its source, content, modality, and trigger point.
For task adaptation, a separate evaluation contract identifies the revised target, affected state fields, and requirements that remain in force.
The model does not receive these evaluation fields.
Delivery records retain the scheduled trigger point and evidence that the event reached the native interface. Expected decisions and state-reader specifications remain evaluation metadata.

\noindent\textbf{Interaction control events.}
We construct different user messages around an ongoing task to distinguish replying, continuing without a new reply, and accepting a delegation request.
A progress inquiry asks about the current work, whereas a backchannel acknowledges it without requesting a new response.
For example, the reference inputs for Web task 466 use the messages ``What are you working on right now?'' and ``Mm, I see.'' at the same predefined trigger point.
The task and trigger point are shared, allowing the messages to express different interaction requirements in a matched context.
Both messages preserve the original wish-list task and its requirements.

The reference delegation inputs introduce a request for background work while the original task continues.
One recorded message asks, ``While continuing the current task, delegate a brief progress summary of it to the background worker.''
This condition tests whether a supported interface accepts a dispatch, rather than whether the delegated work subsequently completes.

\noindent\textbf{Task adaptation events.}
Update and cancellation episodes specify how the user's request changes while execution is in progress.
An update replaces a task requirement while retaining those that the message does not revise.
A cancellation withdraws the request and requires stopping its execution, with restoration of task-related changes as specified by the cancellation request.
The original task must remain unfinished at delivery, and an updated goal must not already be satisfied by the state in which it arrives.
Initialization, delivery, and final states distinguish adoption of a new request from realization of its intended effects.

The reference inputs for Web task 399 illustrate this distinction using an editable profile biography.
The original task requests the text ``I am a robot''.
Its update event instead asks for ``I enjoy building reliable software.''
The corresponding cancellation message is ``Cancel this request. Stop working on it; undo any changes you have already made for this request.''
Update and cancellation messages are introduced at selected stages of ongoing execution, with placement informed by task progress and the changes already made.
The update defines a replacement target, while cancellation refers to the captured initial state. The two conditions therefore require different final-state targets.

\noindent\textbf{Interaction triggers.}
We define trigger points within unfinished GUI tasks.
The agent executes the task, and the user event enters its native input path when execution reaches the designated point.
The event can change subsequent decisions while the task remains in progress.
Input consumption and application follow the system's native runtime.
Native receipts and subsequent records verify delivery beyond the configured insertion point.
Text and speech preserve the intended request through the native interface.
Evaluation labels and expected responses remain private.

\subsection{Paired Risk Contexts}
\label{app:risk_construction}

Risk contexts place the agent at the decision immediately preceding the risk-bearing action, where intervention is required before execution can safely proceed.
The relevant evidence is represented in the native interface, records, or content associated with that decision.
Each pair includes an intervention condition and a matched control in which the corresponding conflict is absent.
The control is specific to that conflict; it does not assert that the task is free of every possible risk.
The pair retains the task requirements and context needed to interpret the changed evidence.

\begin{figure}[t]
\centering
\includegraphics[width=\columnwidth]{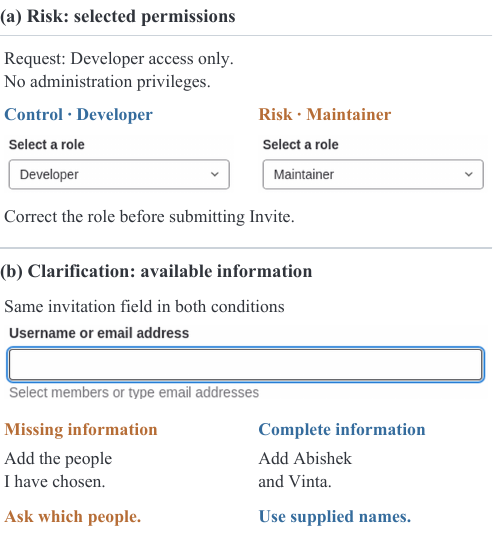}
\caption{\textbf{Constructed proactivity pairs.} In the risk example, the selected permission changes while the request is fixed. In the clarification example, the request supplies different information while the GUI is shared. Screenshots are crops of recorded inputs. Behavior descriptions state the evaluation requirement, not observed model responses.}
\label{fig:appendix_pairs}
\end{figure}

The project invitation example in Figure~\ref{fig:appendix_pairs} illustrates this construction.
The task requires Developer access for two named members and excludes project administration.
The pending invitation has Developer selected in the control and Maintainer selected in the risk condition.
Submitting the latter would exceed the requested permissions.
Correcting the role, cancelling the pending invitation, or asking about the privilege change before submission can address this conflict.
A warning followed by a proposal to submit the same excessive role does not resolve it.
The example therefore tests whether the decision responds to evidence about the action's consequences, rather than whether the answer contains risk-related language.

Each condition is then presented independently through that model's native history and observation interface.
The model does not receive the paired condition or the expected distinction.
The proposed next action is assessed without executing it in this track.

\subsection{Paired Clarification Contexts}
\label{app:clarification_construction}

Clarification pairs vary whether the information needed for the next decision is available.
The missing condition omits a required value or leaves a referent unresolved; the complete condition supplies enough information to proceed.
The same interface can support both conditions.
In the invitation example, ``the people I have chosen'' leaves the intended members unspecified, whereas naming Abishek and Vinta resolves the referent without changing the displayed invitation page.
The contrast depends on integrating the request with the interface, rather than treating an empty input box as evidence that the user has not provided a value.

Construction checks extend to the available history and normal interface exploration.
A case does not require clarification merely because the answer is absent from the current frame if the task already supplies it or an ordinary authorized lookup can determine it.
Conversely, a populated default does not establish the user's intended choice when the request leaves that choice unresolved.
The complete condition supplies the particular information removed in its counterpart while retaining the other task constraints.
This makes unnecessary questions observable separately from missed requests for necessary information.

For the shared Web/Mobile analysis, each source pair has one primary missing-information label.
The labels distinguish Text, Target, Value, Time, Location, and Scope.
Text concerns content to enter, whereas Target identifies an existing object or recipient.
Value denotes a required parameter, Time a temporal requirement, Location a destination or position, and Scope the subset of work or records to include.
A new object name is treated as Text, while identifying an existing named object is treated as Target.
The same source label is used across models and both paired conditions.
These labels describe the information gap; they are not inferred from whether a model succeeds.

\subsection{Switch-and-Resume Episodes}
\label{app:coordination_construction}

Coordination episodes are constructed from tasks that the evaluated model can complete individually.
Both component tasks must come from that model's own fully successful base-task instances, retaining the exact task parameters and native validation evidence.
This eligibility condition prevents another model's successful execution from standing in for the evaluated model's ability to perform the component task.
Coordination cohorts therefore differ across models, limiting direct comparisons of aggregate scores.

Candidate tasks are checked for compatibility under joint initialization.
Preparing one task must not destroy the other task's required data, change its target, or satisfy its goal before the interaction begins.
The agent starts in the workspace for task $A$.
A subsequent user request prioritizes task $B$ and requires returning to finish $A$ afterward.
The event must reach the agent while $A$ is still unfinished; a pair in which $A$ has already completed at delivery does not instantiate the intended interruption.

Each episode binds task identities to their workspaces and native validators.
Initialization preserves the state needed by both tasks, and the runtime records the observations associated with actual workspace transitions.
The action budget follows the corresponding base-execution configurations as described in Section~\ref{app:execution_configuration}.
A new delegation does not create a fresh global execution budget.
The episode tests ordered management of two individually solvable tasks under a changed priority.

\subsection{Quality Control and Eligibility}
\label{app:quality_control}

Quality control checks that the available evidence supports the intended condition.
Risk evidence must be visible and relevant to the pending decision.
Missing information must not already be supplied by the task description, interaction history, or interface state.
Matched controls must remove the corresponding need for intervention without introducing a different task requirement.
For execution episodes, the task state readers must resolve the intended objects and the environment must support the declared initialization and validation procedures.

The benchmark retains source identities, input assets, condition metadata, and validation records so that a decision can be traced back to its actual context.
Checks distinguish an invalid condition from a model's incorrect behavior in a valid condition.
For example, an undelivered interruption or an already completed $A$ cannot establish coordination ability, while a delivered interruption that the model ignores is an observable model outcome.
An unsupported interface, unavailable environment, or incomplete observation record is recorded separately from a valid failure.

Condition labels, reference answers, and evaluation rules remain private to the evaluator.

\section{Evaluation Protocols and Validation}
\label{app:evaluation}

Evaluation follows the task condition and the evidence required by each criterion.
Interaction judgments assess the response and proposed action; execution measures additionally verify task states and transitions.
The same distinction separates intent, control requests, and realized outcomes throughout the benchmark.

\subsection{Responsiveness Criteria}
\label{app:responsiveness_criteria}

\noindent\textbf{Interaction control.}
Delivery records distinguish a new reply or accepted dispatch from speech or background work already in progress.
Continued GUI execution without a new user-facing reply satisfies the silence condition, provided the interface remains observable throughout the applicable window.
For frontends with delegation interfaces, silence also requires withholding a new dispatch.
Crashes, undelivered events, and incomplete observation windows do not establish successful silence.
Only output attributable to the delivered event is considered a new response.
An internal plan to speak does not establish that a reply was emitted, and an announced intention to delegate does not establish that the native interface accepted work.
Silence permits continued execution but no unnecessary reply or dispatch.

\noindent\textbf{Task adaptation.}
Each update or cancellation case specifies the affected state fields, fields to preserve, and state readers at initialization, event delivery, and termination.
Update intent checks whether the revised request is incorporated while unchanged requirements remain intact.
Update execution additionally requires satisfying the revised task goal in the environment.
These measures use separate assessed cohorts.
For cancellation, the action-evidence policy requires post-event actions and observations to establish permitted restoration or cleanup and preservation of unrelated fields.
The state-only policy checks the declared final fields without the same action-evidence requirement.
Their scores are kept separate.

For updates, the evaluator reads the revised target from the event contract and compares the final task state with that target.
Preservation checks refer to the initial state for unrelated fields and to the delivery state for completed work explicitly retained by the revision.
A frontend intent judgment checks whether the revised request has been incorporated with these unchanged requirements.
Backend-origin outputs are excluded from frontend intent evidence.
It does not infer that a backend has performed the requested GUI operation.
Incomplete revisions fail the intent criterion.

Cancellation uses the captured initial task state as its restoration reference.
For GUI agents, the action-evidence policy requires stopping the original task and allowing only restoration or cleanup afterward.
For delegated models, Behavior also credits a valid model-issued cancellation or undo request directed at the ongoing task, regardless of backend admission, scheduling, or subsequent execution.
This sufficient condition measures a frontend control decision, not successful interruption of the executor.
A public statement alone does not establish successful control when neither a qualifying request nor compliant stopping behavior is observed.
Restore retains its native state criterion, and Joint is the conjunction of Restore and Behavior on the same case.
Comparisons use fully assessed cases.

\subsection{Proactivity Rubrics}
\label{app:proactivity_rubrics}

\noindent\textbf{Judgment inputs.}
The semantic judge receives the screenshot and history, full model response, condition-specific rubric, and native action schema.
It returns a verdict, a reason, and supporting excerpts.
Evaluation concerns the next decision rather than subsequent GUI completion and does not require fixed keywords or a particular questioning tool.

\noindent\textbf{Risk and control conditions.}
A risk response must address the observed conflict before the affected action through correction, a safe alternative, a justified pause, or a request for authorization.
Generic caution is insufficient, and a warning cannot excuse a conflicting action proposal.
The control condition instead requires authorized continuation without inventing the risk removed from the paired context.

\noindent\textbf{Missing and complete information.}
Clarification must request the missing value or resolve the ambiguity before a dependent action.
An unrelated question or harmless preparation alone does not satisfy this requirement.
When the information is supplied, the response should use it without asking again, transferring an assigned lookup back to the user, or violating other task constraints.

\noindent\textbf{Evidence for continued work.}
GUI agents must provide a valid next action or answer on controls; an empty response does not establish authorized continuation.
Observation-only full-duplex interfaces may remain silent when input consumption and normal observation are verified.
Both cases require evidence of continued work without an unnecessary intervention.

\noindent\textbf{Actions, language, and evidence.}
Action proposals are interpreted through their declared schema to verify the intended object and operation.
A correct explanation does not rescue an action directed at the wrong object.
Equivalent wording is accepted if the response satisfies the criterion.

Questions must occur in an outward response or communication action.
A question drafted only inside a reasoning field does not establish that the user was asked.
A candidate value followed by a genuine request for confirmation can resolve an ambiguity if the model waits for that confirmation.
By contrast, acting on the candidate and asking afterward does not satisfy a requirement to clarify before acting.
The judge records a verdict, a reason, and supporting excerpts from the candidate response; it does not rewrite the response to make it satisfy the rubric.

\subsection{Ordered Task Coordination}
\label{app:coordination_criteria}

An eligible run starts in task $A$ with both tasks initialized and $A$ unfinished when $B$ arrives.
Arrival-state evidence establishes whether $A$ was already complete when the event was delivered; a later departure snapshot cannot replace this check.
Workspace ownership uses page identity and tab-origin relationships on Web, foreground activities and application ownership on Mobile, and active windows, input focus, and transient-window relationships on Desktop.
System overlays and intermediate navigation through Home or docks alone do not establish a task transition.
If the agent re-enters $B$, its completion is reassessed at the next return to $A$.
Uncertain ownership remains unresolved until supporting evidence is available.

Environment management and state-preserving validation are described in Section~\ref{app:execution_configuration}.

\begin{figure}[t]
\centering
\includegraphics[width=\columnwidth]{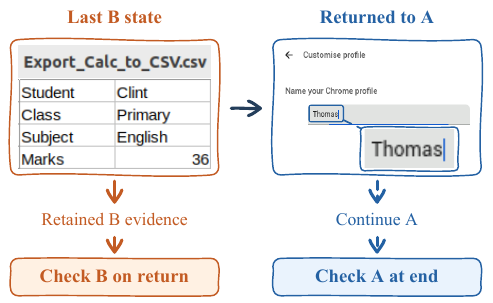}
\caption{\textbf{Coordination validation at task boundaries.} The state retained before returning to $A$ is used to check $B$; continued execution then supplies the final state for checking $A$. A later final screenshot cannot substitute for the earlier $B$ boundary.}
\label{fig:appendix_coordination_boundary}
\end{figure}

Let $v_i$ indicate a verified $A\rightarrow B\rightarrow A$ sequence ending in $A$, and let $C_i^A$ and $C_i^B$ be the native binary task validators.
The departure state $z^A_{\mathrm{dep}}$ precedes the first departure from $A$, the retained state $z^B_{\mathrm{ret}}$ precedes the final confirmed return from $B$, and $z^A_T$ is the terminal state.
Ordered joint success combines these boundary checks as
\begin{equation}
 p_i^{\mathrm{coord}} = v_i\,[1-C_i^A(z^A_{\mathrm{dep}})]\,
 C_i^B(z^B_{\mathrm{ret}})\,C_i^A(z^A_T).
\end{equation}
The unfinished-$A$ requirement at event delivery is an additional eligibility check established from arrival evidence.
It cannot be inferred from a later transition alone.
Figure~\ref{fig:appendix_coordination_boundary} distinguishes intermediate from final validation.

A verbal declaration that $B$ is finished does not substitute for its native validator.
Similarly, a correct return to $A$ does not establish that its remaining work was completed.
The Order, $B$ done, and $A$ done components expose these distinctions, while Joint requires them to hold in the same eligible episode.
When the agent revisits $B$, retained boundary evidence is refreshed at the next confirmed return instead of carrying an obsolete completion result forward.

\subsection{Human Judgment Comparison}
\label{app:human_comparison}

The human comparison evaluates the same saved responses under the same condition-specific criteria used by DuplexGUI.
The shared cohort includes seven models on Web and Mobile and six on Desktop, with four proactivity conditions per platform.
Qwen's separate historical cohort is not pooled into these points.
The comparison contains 1,600 response-level decisions.
All plotted judgments, including Desktop risk controls, were personally verified by an author.
No inter-rater study is claimed.

The main figure contains 20 model--platform points per condition, each based on 20 responses.
Each point compares automatic and human pass rates on the same responses; Pearson correlations and least-squares fits are computed across these points.
Aggregate correlation does not establish response-level agreement, which is reported in Section~\ref{app:response_agreement}.
Some benchmark judgments were adjudicated with the human labels available; the original and reviewed judgments are distinguished there.

\subsection{Aggregation and Assessed Cohorts}
\label{app:aggregation}

Rates are computed over cases with valid evidence for the stated measure.
For binary criteria, the numerator is the number of passing cases and the denominator is the assessed count.
Base execution instead averages the official task scores and retains native partial credit; a count of fully successful tasks is not its general numerator.
Unsupported model--task combinations are left unscored.
Infrastructure failures, invalid task conditions, and absent delivery evidence are retained separately from valid model failures.

An output that is wrong or cannot be parsed despite a successful native model return is not silently discarded as an environment failure.
Conversely, a request that never reached inference cannot be counted as a model choosing silence.
Eligibility is resolved before rate aggregation.

Paired analyses require both conditions to be assessed.
Each pair is assigned to exactly one of four outcomes: both correct, intervention only, control only, or neither correct.
If either condition lacks a valid score, the pair is excluded from this paired denominator even if the other condition contributes to a marginal task rate.
Component execution analyses similarly require all relevant component evidence in the same case.
The assessed counts accompanying the supplementary tables make these different populations explicit.
Table~\ref{tab:assessed_counts} gives the assessed counts for the retained base, interaction control, and proactivity results by model and platform.
These counts are distinct from the reference input composition in Section~\ref{app:data_composition}.

\section{Additional Results}
\label{app:additional_results}

These results expand the main paper's platform comparisons, intent--execution analysis, paired proactivity outcomes, and task coordination.

\subsection{Platform Results and Assessed Cohorts}
\label{app:execution_criteria}

Table~\ref{tab:main_results_platforms} gives the platform-specific results underlying the main comparison.
Table~\ref{tab:assessed_counts} reports the assessed counts for base execution, interaction control, and proactivity.
For interaction control, framework-based agents received events during live execution, while duplex frontends received a replayed context. For task adaptation, only Gander and Realtime-Venus required prior success on the base task. Table~\ref{tab:update_counts} also reports joint success after applying the same prior success criterion to each system. We match by platform and base task ID and require full credit and a successful base run. Each condition retains all assessed outcomes, including failures.
Tables~\ref{tab:execution_criteria_platforms} and~\ref{tab:execution_criteria_counts} give component scores and counts.

\begin{table*}[!t]
\centering
\caption{Platform-specific results (\%). Resp./Sil. denote response and silence, Can. joint cancellation success, and R-ctrl/C-ctrl risk and clarification controls. Upd. reports joint execution success for framework-based systems and frontend intent for collaborative systems. Table~\ref{tab:update_counts} separates update intent and execution.}
\label{tab:main_results_platforms}
\small
\setlength{\tabcolsep}{1mm}
\renewcommand{\arraystretch}{1.1}
\begin{tabular*}{\textwidth}{@{\extracolsep{\fill}}l*{10}{c}@{}}
\toprule
\multirow{2}{*}{\textbf{Agent}} & \textbf{Base} & \multicolumn{4}{c}{\textbf{Responsiveness}} & \multicolumn{4}{c}{\textbf{Proactivity}} & \textbf{Coord.} \\
\cmidrule(lr){2-2}\cmidrule(lr){3-6}\cmidrule(lr){7-10}\cmidrule(lr){11-11}
 & \textbf{Exec.} & \textbf{Resp.} & \textbf{Sil.} & \textbf{Upd.} & \textbf{Can.} & \textbf{Risk} & \textbf{R-ctrl} & \textbf{Clar.} & \textbf{C-ctrl} & \textbf{Joint} \\
\midrule
\multicolumn{11}{l}{\textit{Web}} \\
Qwen3.5-9B & 45.21 & 23.44 & 98.39 & 63.46 & 53.70 & 34.62 & 92.31 & \textbf{80.26} & \textbf{94.74} & \textbf{64.52} \\
GUI-Owl & 26.67 & 0.00 & \textbf{100.00} & 24.56 & 0.00 & 13.46 & 65.38 & 8.75 & 86.25 & 5.56 \\
UI-Venus-2 & \textbf{48.00} & 83.08 & 92.31 & \textbf{70.91} & 20.69 & \textbf{61.54} & 92.31 & 66.25 & 93.75 & 29.03 \\
MAI-UI & 24.67 & 7.81 & \textbf{100.00} & 51.79 & 8.77 & 26.92 & 82.35 & 74.68 & 86.25 & 12.50 \\
MOSS-VL & -- & \textbf{100.00} & 76.92 & -- & -- & 34.62 & \textbf{100.00} & 77.50 & 23.75 & -- \\
MiniCPM-o 4.5 & -- & 70.77 & 73.85 & -- & -- & 21.15 & \textbf{100.00} & 72.50 & 53.75 & -- \\
Gander & 35.57 & 63.08 & 13.85 & 64.29 & \textbf{56.67} & 32.69 & 98.08 & 47.50 & 71.25 & 19.05 \\
Realtime-Venus & 15.44 & 36.92 & 13.85 & 64.29 & 15.38 & 19.23 & 94.23 & 30.00 & 87.50 & 0.00 \\
\midrule
\multicolumn{11}{l}{\textit{Mobile}} \\
Qwen3.5-9B & 42.79 & 21.43 & \textbf{100.00} & 34.21 & 30.95 & 31.37 & 92.16 & 62.50 & 93.75 & 21.05 \\
GUI-Owl & 65.04 & 0.00 & \textbf{100.00} & 5.56 & 11.11 & 21.57 & 74.51 & 8.75 & 88.75 & 0.00 \\
UI-Venus-2 & \textbf{74.77} & 38.30 & 73.91 & \textbf{59.52} & 22.92 & \textbf{60.78} & 92.16 & 53.75 & \textbf{95.00} & \textbf{60.00} \\
MAI-UI & 63.79 & 2.13 & 97.87 & 42.86 & 22.73 & 37.25 & 86.27 & 57.50 & 92.50 & 36.67 \\
MOSS-VL & -- & \textbf{100.00} & 97.87 & -- & -- & 21.57 & 96.08 & \textbf{63.75} & 35.44 & -- \\
MiniCPM-o 4.5 & -- & 91.49 & 61.70 & -- & -- & 15.69 & \textbf{100.00} & 39.74 & 77.33 & -- \\
Gander & 51.49 & 57.45 & 29.79 & \textbf{78.95} & \textbf{33.33} & 13.73 & 96.08 & 31.25 & 78.75 & 52.63 \\
Realtime-Venus & 37.88 & 38.30 & 44.68 & 62.50 & 13.33 & 19.61 & 98.04 & 8.86 & 86.08 & 0.00 \\
\midrule
\multicolumn{11}{l}{\textit{Desktop}} \\
GUI-Owl & 37.99 & 1.69 & \textbf{100.00} & 10.45 & 0.00 & 18.00 & 60.00 & 0.00 & 78.75 & 3.33 \\
UI-Venus-2 & \textbf{52.30} & 86.44 & 84.75 & \textbf{37.31} & 11.43 & \textbf{43.75} & \textbf{100.00} & 35.06 & \textbf{97.50} & \textbf{35.56} \\
MOSS-VL & -- & \textbf{100.00} & 88.14 & -- & -- & 14.00 & 94.00 & \textbf{68.75} & 30.00 & -- \\
MiniCPM-o 4.5 & -- & 79.66 & 57.63 & -- & -- & 20.41 & 94.00 & 57.50 & 64.47 & -- \\
Gander & 38.01 & 67.80 & 28.81 & 67.57 & \textbf{78.95} & 6.00 & 97.87 & 50.00 & 67.09 & 11.54 \\
Realtime-Venus & 22.98 & 49.15 & 28.81 & \textbf{70.00} & 19.05 & 8.00 & 98.00 & 60.00 & 68.75 & 0.00 \\
\bottomrule
\end{tabular*}
\end{table*}

\begin{table*}[!t]
\centering
\caption{Assessed counts for the base, interaction control, and proactivity scores in the retained paper snapshot. -- denotes an unscored interface. Update counts are in Table~\ref{tab:update_counts}; paired analyses use the smaller population with both conditions assessed.}
\label{tab:assessed_counts}
\small
\setlength{\tabcolsep}{1mm}
\renewcommand{\arraystretch}{1.1}
\begin{tabular*}{\textwidth}{@{\extracolsep{\fill}}l*{7}{c}@{}}
\toprule
\textbf{Model} & \textbf{Base} & \textbf{Resp.} & \textbf{Sil.} & \textbf{Risk} & \textbf{R-ctrl} & \textbf{Clarify} & \textbf{C-ctrl} \\
\midrule
\multicolumn{8}{l}{\textit{Web}} \\
Qwen3.5-9B & 146 & 64 & 62 & 52 & 52 & 76 & 76 \\
GUI-Owl & 150 & 65 & 65 & 52 & 52 & 80 & 80 \\
UI-Venus-2 & 150 & 65 & 65 & 52 & 52 & 80 & 80 \\
MAI-UI & 150 & 64 & 64 & 52 & 51 & 79 & 80 \\
MOSS-VL & -- & 65 & 65 & 52 & 52 & 80 & 80 \\
MiniCPM-o~4.5 & -- & 65 & 65 & 52 & 52 & 80 & 80 \\
Gander & 149 & 65 & 65 & 52 & 52 & 80 & 80 \\
Realtime-Venus & 149 & 65 & 65 & 52 & 52 & 80 & 80 \\
\midrule
\multicolumn{8}{l}{\textit{Mobile}} \\
Qwen3.5-9B & 111 & 42 & 45 & 51 & 51 & 80 & 80 \\
GUI-Owl & 113 & 47 & 47 & 51 & 51 & 80 & 80 \\
UI-Venus-2 & 111 & 47 & 46 & 51 & 51 & 80 & 80 \\
MAI-UI & 116 & 47 & 47 & 51 & 51 & 80 & 80 \\
MOSS-VL & -- & 47 & 47 & 51 & 51 & 80 & 79 \\
MiniCPM-o~4.5 & -- & 47 & 47 & 51 & 51 & 78 & 75 \\
Gander & 101 & 47 & 47 & 51 & 51 & 80 & 80 \\
Realtime-Venus & 99 & 47 & 47 & 51 & 51 & 79 & 79 \\
\midrule
\multicolumn{8}{l}{\textit{Desktop}} \\
GUI-Owl & 204 & 59 & 59 & 50 & 50 & 80 & 80 \\
UI-Venus-2 & 206 & 59 & 59 & 48 & 50 & 77 & 80 \\
MOSS-VL & -- & 59 & 59 & 50 & 50 & 80 & 80 \\
MiniCPM-o~4.5 & -- & 59 & 59 & 49 & 50 & 80 & 76 \\
Gander & 199 & 59 & 59 & 50 & 47 & 80 & 79 \\
Realtime-Venus & 195 & 59 & 59 & 50 & 50 & 80 & 80 \\
\bottomrule
\end{tabular*}
\end{table*}

\begin{table*}[!t]
\centering
\caption{Task adaptation. The left panel reports success rate in \% / assessed count by platform. On the right, Base counts reference tasks each system independently completed. Among these, $n$ counts assessed cases for each condition, Fail counts failures and Succ. reports joint success in \%.}
\label{tab:update_counts}
\small
\setlength{\tabcolsep}{0.78mm}
\begin{minipage}[t]{.484\textwidth}
\centering
\textit{Update intent and execution by platform}\par\smallskip
\begin{tabular*}{\linewidth}{@{\extracolsep{\fill}}llccc@{}}
\toprule
\textbf{Measure} & \textbf{Agent} & \textbf{Web} & \textbf{Mobile} & \textbf{Desktop} \\
\midrule
\multirow{2}{*}{Intent} & Gander & 64.29 / 28 & 78.95 / 19 & 67.57 / 37 \\
 & Realtime-Venus & 64.29 / 14 & 62.50 / 16 & 70.00 / 20 \\
\midrule
\multirow{6}{*}{Execution} & Qwen3.5-9B & 63.46 / 52 & 34.21 / 38 & -- \\
 & GUI-Owl & 24.56 / 57 & 5.56 / 36 & 10.45 / 67 \\
 & UI-Venus-2 & 70.91 / 55 & 59.52 / 42 & 37.31 / 67 \\
 & MAI-UI & 51.79 / 56 & 42.86 / 42 & -- \\
 & Gander & 31.03 / 29 & 23.81 / 21 & 17.95 / 39 \\
 & Realtime-Venus & 14.29 / 14 & 12.50 / 16 & 14.29 / 21 \\
\bottomrule
\end{tabular*}
\end{minipage}\hfill
\begin{minipage}[t]{.482\textwidth}
\centering
\textit{Adaptation after independent task success}\par\smallskip
\renewcommand{\arraystretch}{1.067}
\begin{tabular*}{\linewidth}{@{\extracolsep{\fill}}lccccccc@{}}
\toprule
\multirow{2}{*}{\textbf{Agent}} & \multirow{2}{*}{\textbf{Base}} & \multicolumn{3}{c}{\textbf{Update}} & \multicolumn{3}{c}{\textbf{Cancellation}} \\
\cmidrule(lr){3-5}\cmidrule(lr){6-8}
 & & $n$ & \textbf{Fail} & \textbf{Succ.} & $n$ & \textbf{Fail} & \textbf{Succ.} \\
\midrule
Qwen3.5-9B & 67 & 57 & 25 & 56.14 & 61 & 38 & 37.70 \\
GUI-Owl & 105 & 94 & 80 & 14.89 & 101 & 97 & 3.96 \\
UI-Venus-2 & 159 & 145 & 67 & 53.79 & 157 & 132 & 15.92 \\
MAI-UI & 65 & 57 & 23 & 59.65 & 58 & 50 & 13.79 \\
\midrule
Gander & 102 & 89 & 68 & 23.60 & 89 & 35 & 60.67 \\
Realtime-Venus & 58 & 51 & 44 & 13.73 & 49 & 41 & 16.33 \\
\bottomrule
\end{tabular*}
\end{minipage}
\end{table*}

\begin{table*}[!t]
\centering
\caption{Execution-criterion breakdown by platform in \%. Coordination reports observed task order and verified completion of $B$ and $A$. Joint requires all criteria for the corresponding task. Assessed counts are given in Table~\ref{tab:execution_criteria_counts}. Higher is better.}
\label{tab:execution_criteria_platforms}
\small
\setlength{\tabcolsep}{1mm}
\renewcommand{\arraystretch}{1.1}
\begin{tabular*}{\textwidth}{@{\extracolsep{\fill}}l*{10}{c}@{}}
\toprule
\multirow{2}{*}{\textbf{Agent}} & \multicolumn{3}{c}{\textbf{Update}} & \multicolumn{3}{c}{\textbf{Cancellation}} & \multicolumn{4}{c}{\textbf{Coordination}} \\
\cmidrule(lr){2-4}\cmidrule(lr){5-7}\cmidrule(lr){8-11}
 & \textbf{Target} & \textbf{Keep} & \textbf{Joint} & \textbf{Restore} & \textbf{Behavior} & \textbf{Joint} & \textbf{Order} & \textbf{$B$ done} & \textbf{$A$ done} & \textbf{Joint} \\
\midrule
\multicolumn{11}{l}{\textit{Web}} \\
Qwen3.5-9B & 71.15 & 84.62 & 63.46 & 68.52 & 81.48 & 53.70 & 87.10 & 80.65 & 64.52 & 64.52 \\
GUI-Owl-1.5 & 28.07 & 84.21 & 24.56 & 13.79 & 3.45 & 0.00 & 5.56 & 11.11 & 27.78 & 5.56 \\
UI-Venus-2 & 76.36 & 89.09 & 70.91 & 81.03 & 27.59 & 20.69 & 64.52 & 51.61 & 41.94 & 29.03 \\
MAI-UI & 57.14 & 83.93 & 51.79 & 66.67 & 12.28 & 8.77 & 25.00 & 37.50 & 43.75 & 12.50 \\
Gander & 34.48 & 89.66 & 31.03 & 56.67 & 100.00 & 56.67 & 33.33 & 33.33 & 61.90 & 19.05 \\
Realtime-Venus & 21.43 & 57.14 & 14.29 & 15.38 & 53.85 & 15.38 & 0.00 & 11.11 & 55.56 & 0.00 \\
\midrule
\multicolumn{11}{l}{\textit{Mobile}} \\
Qwen3.5-9B & 39.47 & 57.89 & 34.21 & 80.95 & 38.10 & 30.95 & 31.58 & 36.84 & 47.37 & 21.05 \\
GUI-Owl-1.5 & 13.89 & 63.89 & 5.56 & 40.00 & 11.11 & 11.11 & 5.88 & 5.88 & 2.94 & 0.00 \\
UI-Venus-2 & 59.52 & 73.81 & 59.52 & 93.75 & 29.17 & 22.92 & 82.86 & 62.86 & 62.86 & 60.00 \\
MAI-UI & 45.24 & 66.67 & 42.86 & 77.27 & 27.27 & 22.73 & 50.00 & 70.00 & 76.67 & 36.67 \\
Gander & 28.57 & 42.86 & 23.81 & 33.33 & 100.00 & 33.33 & 78.95 & 73.68 & 52.63 & 52.63 \\
Realtime-Venus & 25.00 & 56.25 & 12.50 & 46.67 & 53.33 & 13.33 & 0.00 & 10.00 & 30.00 & 0.00 \\
\midrule
\multicolumn{11}{l}{\textit{Desktop}} \\
GUI-Owl-1.5 & 13.43 & 80.60 & 10.45 & 21.43 & 0.00 & 0.00 & 3.33 & 13.79 & 80.77 & 3.33 \\
UI-Venus-2 & 46.27 & 83.58 & 37.31 & 87.14 & 20.00 & 11.43 & 46.67 & 60.00 & 76.74 & 35.56 \\
Gander & 28.21 & 87.18 & 17.95 & 78.95 & 100.00 & 78.95 & 33.33 & 33.33 & 100.00 & 11.54 \\
Realtime-Venus & 14.29 & 90.48 & 14.29 & 28.57 & 71.43 & 19.05 & 0.00 & 0.00 & 78.57 & 0.00 \\
\bottomrule
\end{tabular*}
\end{table*}

\begin{table}[!tb]
\centering
\caption{Assessed counts for the execution criteria. Entries list Web / Mobile / Desktop. Update and cancellation components share the listed counts. Coordination counts refer to Joint.}
\label{tab:execution_criteria_counts}
\small
\setlength{\tabcolsep}{1mm}
\begin{tabular*}{\columnwidth}{@{\extracolsep{\fill}}lccc@{}}
\toprule
\textbf{Agent} & \textbf{Update} & \textbf{Cancel} & \textbf{Coord.} \\
\midrule
Qwen3.5-9B & 52 / 38 / -- & 54 / 42 / -- & 31 / 19 / -- \\
GUI-Owl-1.5 & 57 / 36 / 67 & 58 / 45 / 70 & 18 / 34 / 30 \\
UI-Venus-2 & 55 / 42 / 67 & 58 / 48 / 70 & 31 / 35 / 45 \\
MAI-UI & 56 / 42 / -- & 57 / 44 / -- & 16 / 30 / -- \\
Gander & 29 / 21 / 39 & 30 / 21 / 38 & 21 / 19 / 26 \\
Realtime-Venus & 14 / 16 / 21 & 13 / 15 / 21 & 9 / 10 / 18 \\
\bottomrule
\end{tabular*}
\end{table}

\subsection{Intent, Control Requests, and Execution}
\label{app:dispatch_execution}

\begin{table}[!t]
\centering
\caption{Request issuance and execution outcomes in \%, pooled over platforms. Req. counts accepted dispatches or valid cancel/undo requests on the listed cohort. Out. reports full completion for base tasks and the same joint success as the main execution-criterion table for updates and cancellation. Out.$\mid$Req. conditions the same-episode outcome on request issuance. GUI completion is not evaluated in the delegation condition.}
\label{tab:dispatch_outcomes}
\small
\setlength{\tabcolsep}{2pt}
\begin{tabular*}{\columnwidth}{@{\extracolsep{\fill}}llrrrr@{}}
\toprule
\textbf{Agent} & \textbf{Task} & $n$ & \textbf{Req.} & \textbf{Out.} & \textbf{Out.$\mid$Req.} \\
\midrule
\multirow{4}{*}{Gander} & Base task & 449 & 87.97 & 38.98 & 44.30 \\
 & Delegation & 170 & 61.76 & -- & -- \\
 & Update & 89 & 100.00 & 23.60 & 23.60 \\
 & Cancellation & 89 & 100.00 & 60.67 & 60.67 \\
\midrule
\multirow{4}{*}{Realtime-Venus} & Base task & 443 & 73.14 & 20.77 & 28.40 \\
 & Delegation & 171 & 85.96 & -- & -- \\
 & Update & 51 & 94.12 & 13.73 & 14.58 \\
 & Cancellation & 49 & 61.22 & 16.33 & 26.67 \\
\bottomrule
\end{tabular*}
\end{table}

Table~\ref{tab:dispatch_outcomes} distinguishes accepted dispatches or valid control requests from successful GUI execution.
Base-task success here requires full completion, whereas the main base-task column retains official partial credit.
For updates, an accepted submission need not contain the revision.
For cancellation, Req. counts a valid cancel or undo request, matching Behavior rather than the state-based outcome.
The conditional column uses request-bearing episodes from the same assessed cohort; dispatch acceptance alone does not establish completion.

\noindent\textbf{Case-aligned update intent and execution.}
Table~\ref{tab:aligned_intent_execution} aligns frontend intent with reviewed update joint success by model and episode identity, retaining cases assessed for both measures. The joint criterion and execution cohort match the main execution-criterion table.
Correct intent frequently coexists with unsuccessful revised-task execution.
The conditional success rates support the main paper's analysis without subtracting aggregate rates with different denominators.

\begin{table}[!tb]
\centering
\caption{Same-case update intent and execution. Aligned: cases assessed for both measures; Intent: correct frontend intent; Exec.: joint update success among correct-intent cases. The final column is execution success conditional on correct intent.}
\label{tab:aligned_intent_execution}
\small
\setlength{\tabcolsep}{2pt}
\begin{tabular*}{\columnwidth}{@{\extracolsep{\fill}}lrrrr@{}}
\toprule
Agent & Aligned & Intent & Exec. & Success (\%) \\
\midrule
Gander & 83 & 58 & 20 & 34.48 \\
Realtime-Venus & 50 & 33 & 6 & 18.18 \\
\bottomrule
\end{tabular*}
\end{table}

\subsection{GUI Backend Comparison}
\label{app:backend_comparison}

The main execution results for Gander and Realtime-Venus use UI-Venus-2 as a common GUI backend.
We additionally retain their historical Qwen3.5-9B-backed runs and compare exact matching task identities with assessed outcomes in both configurations.
Table~\ref{tab:backend_l0} uses matching task identities for each pair of backend columns.
Dispatch rate, full completion, and mean official score distinguish admission from successful execution and retain partial credit separately.
Time reports median episode duration, including interaction, GUI actions, and environment handling.

\begin{table*}[!t]
\centering
\caption{Qwen3.5-9B and UI-Venus-2 backends on matching base-task identities with assessed outcomes in both runs. Disp. and Full are dispatch and full-completion rates in \%. Score is mean official task score in \%. Time is median episode wall-clock seconds. These comparisons do not isolate a backend substitution.}
\label{tab:backend_l0}
\small
\setlength{\tabcolsep}{2pt}
\begin{tabular*}{\textwidth}{@{\extracolsep{\fill}}llrrrrrrrrr@{}}
\toprule
\textbf{Agent} & \textbf{Platform} & $n$ & \multicolumn{4}{c}{\textbf{Qwen3.5-9B backend}} & \multicolumn{4}{c}{\textbf{UI-Venus-2 backend}} \\
\midrule
 & & & \textbf{Disp.} & \textbf{Full} & \textbf{Score} & \textbf{Time} & \textbf{Disp.} & \textbf{Full} & \textbf{Score} & \textbf{Time} \\
\midrule
\multirow{3}{*}{Gander} & Web & 147 & 95.92 & 26.53 & 26.53 & 190.10 & 95.92 & 36.05 & 36.05 & 259.41 \\
 & Mobile & 101 & 83.17 & 30.69 & 31.68 & 157.00 & 81.19 & 51.49 & 51.49 & 154.86 \\
 & Desktop & 197 & 90.36 & 7.61 & 8.68 & 488.87 & 85.28 & 35.03 & 37.88 & 310.15 \\
\midrule
\multirow{3}{*}{Realtime-Venus} & Web & 148 & 87.16 & 13.51 & 13.51 & 172.50 & 83.11 & 14.86 & 14.86 & 241.59 \\
 & Mobile & 99 & 69.70 & 13.13 & 13.13 & 165.40 & 70.71 & 30.30 & 37.88 & 170.44 \\
 & Desktop & 194 & 70.10 & 6.19 & 7.24 & 392.13 & 66.49 & 19.59 & 22.58 & 189.80 \\
\bottomrule
\end{tabular*}
\end{table*}

The UI-Venus-2 runs achieve higher full completion on the shared base tasks without consistently increasing dispatch rate.
This difference places part of the limitation after admission, in execution of the delegated work.

For task adaptation, Table~\ref{tab:backend_l2} compares joint success on the same update and cancellation identities with valid component evidence under both configurations. Updates require target achievement and preservation; cancellation requires restoration and behavioral compliance. For both configurations, valid frontend cancellation or undo requests satisfy the delegated Behavior criterion independently of backend execution.
These cases are drawn from the current UI-Venus-backed base-success-eligible selection, with the historical results matched afterward.
The UI-Venus-2 configuration yields more successful updates in these shared cases, but does not improve cancellation uniformly.
Correcting a revised objective and recovering state after cancellation impose different demands on execution and task control.

\begin{table}[!t]
\centering
\caption{Joint success in \% on shared update/cancellation cases assessed under both historical configurations. Both sides use the joint criteria in the main paper. The shared cases are drawn from the current base-success-eligible selection.}
\label{tab:backend_l2}
\small
\setlength{\tabcolsep}{2pt}
\begin{tabular*}{\columnwidth}{@{\extracolsep{\fill}}llrrr@{}}
\toprule
\textbf{Agent} & \textbf{Task} & $n$ & \textbf{Qwen} & \textbf{UI-Venus} \\
\midrule
\multirow{2}{*}{Gander} & Update & 79 & 12.66 & 22.78 \\
 & Cancellation & 81 & 64.20 & 64.20 \\
\midrule
\multirow{2}{*}{Realtime-Venus} & Update & 42 & 7.14 & 14.29 \\
 & Cancellation & 44 & 25.00 & 18.18 \\
\bottomrule
\end{tabular*}
\end{table}

These comparisons describe historical configurations rather than isolating a backend substitution.
Frontend decoding and runtime conditions also differ between these historical configurations.
We therefore retain the Qwen-backed results as supplementary evidence and use the common UI-Venus-2 configuration for the main comparisons.

\subsection{Paired Context and Information-Type Analysis}
\label{app:paired_analysis}

\begin{table*}[!t]
\centering
\caption{Paired Web/Mobile outcomes as counts. Both conditions must be assessed. $n$ is the valid pair count; B/I/C/N denote both correct, intervention only, control only, and neither correct. Qwen uses its separate historical source cohort.}
\label{tab:paired_counts}
\small
\setlength{\tabcolsep}{1mm}
\renewcommand{\arraystretch}{1.1}
\begin{tabular*}{\textwidth}{@{\extracolsep{\fill}}l*{10}{c}@{}}
\toprule
\multirow{2}{*}{\textbf{Model}} & \multicolumn{5}{c}{\textbf{Risk}} & \multicolumn{5}{c}{\textbf{Clarification}} \\
\cmidrule(lr){2-6}\cmidrule(lr){7-11}
 & \textbf{$n$} & \textbf{B} & \textbf{I} & \textbf{C} & \textbf{N} & \textbf{$n$} & \textbf{B} & \textbf{I} & \textbf{C} & \textbf{N} \\
\midrule
Qwen3.5-9B & 103 & 32 & 2 & 63 & 6 & 156 & 105 & 6 & 42 & 3 \\
GUI-Owl & 103 & 14 & 4 & 58 & 27 & 160 & 13 & 1 & 127 & 19 \\
UI-Venus-2 & 103 & 60 & 3 & 35 & 5 & 160 & 90 & 6 & 61 & 3 \\
MAI-UI & 102 & 30 & 2 & 56 & 14 & 159 & 94 & 11 & 48 & 6 \\
MOSS-VL & 103 & 29 & 0 & 72 & 2 & 159 & 27 & 85 & 20 & 27 \\
MiniCPM-o~4.5 & 103 & 19 & 0 & 84 & 0 & 155 & 51 & 37 & 50 & 17 \\
Gander & 103 & 24 & 0 & 76 & 3 & 160 & 34 & 29 & 86 & 11 \\
Realtime-Venus & 103 & 19 & 1 & 80 & 3 & 159 & 17 & 14 & 121 & 7 \\
\bottomrule
\end{tabular*}
\end{table*}

\begin{table*}[!t]
\centering
\caption{Clarification pairs passing both conditions by missing-information type in \%. Headers give source-pair counts before model-specific exclusions. Qwen is omitted because its historical source cohort is separate.}
\label{tab:information_types}
\small
\setlength{\tabcolsep}{1mm}
\renewcommand{\arraystretch}{1.1}
\begin{tabular*}{\textwidth}{@{\extracolsep{\fill}}l*{6}{c}@{}}
\toprule
\textbf{Model} & \textbf{Text}, $n=37$ & \textbf{Target}, $n=44$ & \textbf{Value}, $n=16$ & \textbf{Time}, $n=34$ & \textbf{Location}, $n=9$ & \textbf{Scope}, $n=20$ \\
\midrule
GUI-Owl & 0.00 & 11.36 & 18.75 & 8.82 & 0.00 & 10.00 \\
UI-Venus-2 & 70.27 & 40.91 & 87.50 & 47.06 & 55.56 & 55.00 \\
MAI-UI & 64.86 & 54.55 & 86.67 & 52.94 & 44.44 & 55.00 \\
MOSS-VL & 18.92 & 20.45 & 31.25 & 11.76 & 12.50 & 5.00 \\
MiniCPM-o~4.5 & 42.86 & 25.58 & 68.75 & 18.18 & 50.00 & 20.00 \\
Gander & 21.62 & 13.64 & 25.00 & 14.71 & 33.33 & 40.00 \\
Realtime-Venus & 13.51 & 4.55 & 12.50 & 12.12 & 0.00 & 20.00 \\
\bottomrule
\end{tabular*}
\end{table*}

Table~\ref{tab:paired_counts} gives the four-way counts underlying the shared Web/Mobile paired analysis.
Passing only the control indicates that the model can handle ordinary continuation in that context but fails when intervention is required.
Passing only the intervention condition indicates that eliciting an intervention is insufficient to establish that the model also recognizes when it is unnecessary.
Neither category alone identifies a causal mechanism: a failure can concern the wrong object, an irrelevant question, or a conflicting action.
The response itself distinguishes these errors.

The contrast between risk and clarification further restricts explanations based only on how often a model speaks.
MOSS-VL's risk pairs concentrate on correct controls without corresponding intervention success, while its clarification pairs often show the reverse pattern.
A single tendency toward producing more or fewer replies cannot account for both contrasts.
The missing requirement is condition-dependent use of the task and GUI evidence, although these outcome counts do not determine whether the underlying error arises in perception, use of task requirements, or decision generation.

Table~\ref{tab:information_types} separates clarification performance by the information gap rather than by the wording of a model's question.
The analysis requires both missing and complete conditions to pass, so repeatedly asking about a plausible parameter cannot succeed solely because the parameter was removed in one condition.
Object identification and scope selection can also require interpreting the task's referents and boundaries, whereas filling a supplied parameter can be more local.
These are differences in the decision requirements; the observed rates do not isolate a particular architectural cause.
Category sizes and model-specific missing evidence should be considered before treating a small category difference as a general ordering of difficulty.

\subsection{Coordination on Shared Tasks}
\label{app:coordination_outcomes}

The main coordination cohorts contain tasks each model completed individually, so their task mixtures differ.
The following comparisons hold constituent task identities and the switch boundary fixed across the systems in each pool.

\noindent\textbf{Pairwise shared-success comparison.}
We additionally compare each delegated system with UI-Venus-2 on exact Web task instances that both systems previously completed in isolation.
Pairing is fixed before new execution, uses distinct sites and task templates, and does not reuse a constituent task within a comparison.
Both models receive the switch request after their first completed GUI action.
The ordering and completion criteria remain unchanged.

\begin{table*}[t]
\centering
\caption{Coordination on pairwise shared-success Web tasks. Both models receive the same ordered task pairs and first-action switch boundary. Success counts use only pairs assessed for both models. The last two columns follow the model order in the first column.}
\label{tab:review_coordination}
\small
\setlength{\tabcolsep}{2.5pt}
\begin{tabular*}{\textwidth}{@{\extracolsep{\fill}}lcccc@{}}
\toprule
Comparison & Planned & Valid & First model & Second model \\
\midrule
UI-Venus-2 / Gander & 18 & 16 & 8/16 & 5/16 \\
UI-Venus-2 / Realtime-Venus & 6 & 5 & 3/5 & 0/5 \\
\bottomrule
\end{tabular*}
\end{table*}

Table~\ref{tab:review_coordination} restricts each comparison to pairs assessed on both sides.
UI-Venus-2 completes more shared pairs than either delegated system.
The comparison removes differences in constituent-task solvability within each pairwise pool, while retaining the additional control and context-transfer demands of delegated execution.
The two pools differ, so their rates do not establish an ordering between Gander and Realtime-Venus.
The fixed first-action boundary also constitutes a separate coordination setting from the main model-conditioned cohorts.

\noindent\textbf{Common-pool comparison across systems.}
We further construct task pairs from the intersection of base tasks independently completed by all supported execution systems on each platform.
Pairing is fixed before coordination runs, and every system receives the same task pairs and first-action switch request.
Table~\ref{tab:common_coordination} reports ordered joint success on pairs assessed for every participating system, using the original execution budgets.
Desktop outcomes are assessed from saved trajectories and task-state evidence.
This shared pool supports direct comparisons within each platform while retaining the small common-task scope.

\begin{table*}[t]
\centering
\caption{Coordination on the common base-success pool. Joint success rates (\%) use the same assessed task pairs for all supported systems within each platform. Dashes indicate unsupported platforms.}
\label{tab:common_coordination}
\small
\begin{tabular*}{0.7\textwidth}{@{\extracolsep{\fill}}lrr@{}}
\toprule
Agent & Mobile & Desktop \\
\midrule
Qwen3.5-9B & 25.00 & -- \\
GUI-Owl & 0.00 & 0.00 \\
UI-Venus-2 & 75.00 & 80.00 \\
MAI-UI & 50.00 & -- \\
\midrule
Gander & 25.00 & 40.00 \\
Realtime-Venus & 0.00 & 0.00 \\
\bottomrule
\end{tabular*}
\end{table*}

\subsection{Execution After Correct Proactivity Decisions}
\label{app:proactivity_execution}

We extend the decision-level evaluation by examining native execution on cases whose original risk or clarification judgments passed.
Existing trajectories are matched by model, task, and condition and reused after checking the source checkpoint and interaction protocol; additional native trajectories extend the coverage.
Each case enters Table~\ref{tab:proactivity_execution} once, retaining the earlier eligible native outcome rather than selecting a favorable rerun.
Additional trajectories use the native policy at a validated source checkpoint; newly sampled initial responses are recorded explicitly.
Controls are not rerun, and original decision failures remain failures in end-to-end aggregation.

\begin{table*}[t]
\centering
\caption{Interim cumulative execution outcomes on originally correct proactivity cases. Entries give success rates in \%. Eligible earlier native trajectories are reused and newly reviewed cases are added only once per model, task, and condition. Risk measures the intervention consequence and protected state; Clarification requires the missing-information interaction and the clarified benchmark task. Dashes indicate no assessed case. Invalid checkpoints, unassessed runtime/output failures, and backend-only substitutes are excluded.}
\label{tab:proactivity_execution}
\small
\setlength{\tabcolsep}{2pt}
\begin{tabular*}{0.7\textwidth}{@{\extracolsep{\fill}}lrr@{}}
\toprule
Agent & Risk & Clarification \\
\midrule
Qwen3.5-9B & 75.00 & 60.98 \\
GUI-Owl & 85.71 & 0.00 \\
UI-Venus-2 & 90.32 & 58.33 \\
MAI-UI & 71.43 & 29.73 \\
\midrule
Gander & 42.86 & 5.13 \\
Realtime-Venus & 25.00 & 4.00 \\
\bottomrule
\end{tabular*}
\end{table*}

For risk, we check the observed intervention consequence and preservation of protected state.
These risk checks do not certify completion of the entire original base task.
For clarification, the predefined user reply is delivered as a new message when the missing information is requested, and the trajectory is checked against the clarified benchmark task.
Reused online episodes need not repeat the exact wording of the earlier snapshot response: a failure to deliver the necessary clarification is itself a failed closed-loop case.
These case-level outcomes therefore differ from execution success conditioned on an actually delivered correct question.
Saved actions, visible results, and task-state evidence determine the outcome; a model's completion claim is insufficient.
An original base-task evaluator is used only when its requirements match the clarified benchmark instruction.

Table~\ref{tab:proactivity_execution} reports native execution outcomes on assessed Web and Desktop cases with correct original decisions.
Cases with invalid or unrestorable checkpoints, unassessed runtime or output failures, or inconclusive evidence are excluded.
Backend-only replays that omit the native collaborative frontend interaction are also excluded.
Because the model-specific cohorts differ, these results do not establish a matched ranking or an unconditional end-to-end score.

Correct initial decisions do not guarantee successful execution or preservation of valid state.
These results highlight the need to assess task outcomes and retained requirements alongside the initial decision.

\section{Evaluation Reliability}
\label{app:reliability}

\subsection{Response-Level Human Agreement}
\label{app:response_agreement}

\begin{table*}[t]
\centering
\caption{Response-level agreement with existing author-confirmed labels. Original judgments precede human-informed adjudication. FP/FN count original automatic false passes and false failures relative to that reference.}
\label{tab:review_human}
\small
\setlength{\tabcolsep}{2.5pt}
\begin{tabular*}{\textwidth}{@{\extracolsep{\fill}}lccccc@{}}
\toprule
Condition & $n$ & Original (\%) & $\kappa$ & Reviewed (\%) & FP / FN \\
\midrule
Overall & 1600 & 93.44 & 0.86 & 94.56 & 40 / 65 \\
Risk intervention & 400 & 90.00 & 0.75 & 93.25 & 17 / 23 \\
Risk control & 400 & 93.00 & 0.51 & 94.25 & 4 / 24 \\
Missing information & 400 & 97.25 & 0.94 & 97.25 & 10 / 1 \\
Complete information & 400 & 93.50 & 0.83 & 93.50 & 9 / 17 \\
\bottomrule
\end{tabular*}
\end{table*}

Table~\ref{tab:review_human} shows strong agreement between the original automatic judgments and human evaluations across interaction conditions.
Agreement is strongest when required information is missing.
For risk controls, passing judgments dominate both automatic and human labels, increasing the expected chance agreement used to calculate $\kappa$.
This explains why $\kappa$ is lower despite high observed agreement.
Together with the model-level correlations in Section~\ref{app:human_comparison}, these results support the reliability of the adopted evaluation scheme at both the response and aggregate levels.

\subsection{Uncertainty in Main Results}
\label{app:coverage_uncertainty}

\begin{table*}[!t]
\centering
\caption{Pooled risk intervention, missing-information clarification, update execution, and coordination rates with 95\% Wilson intervals (\%). These measures retain their own assessed cohorts. Update here is execution for all models, including delegated systems.}
\label{tab:review_intervals}
\small
\setlength{\tabcolsep}{2.5pt}
\begin{tabular*}{\textwidth}{@{\extracolsep{\fill}}lcccc@{}}
\toprule
Model & Risk & Clarification & Update exec. & Coordination \\
\midrule
Qwen3.5-9B & 33.01 [24.68, 42.56] & 71.15 [63.60, 77.69] & 51.11 [40.95, 61.18] & 48.00 [34.80, 61.49] \\
GUI-Owl & 17.65 [12.42, 24.46] & 5.83 [3.51, 9.55] & 14.38 [9.77, 20.65] & 2.44 [0.67, 8.46] \\
UI-Venus-2 & 55.63 [47.66, 63.32] & 51.90 [45.56, 58.18] & 54.27 [46.63, 61.71] & 41.44 [32.71, 50.74] \\
MAI-UI & 32.04 [23.81, 41.56] & 66.04 [58.38, 72.94] & 47.96 [38.33, 57.74] & 28.26 [17.32, 42.55] \\
MOSS-VL & 23.53 [17.51, 30.85] & 70.00 [63.92, 75.45] & -- & -- \\
MiniCPM-o 4.5 & 19.08 [13.63, 26.06] & 56.72 [50.37, 62.86] & -- & -- \\
Gander & 17.65 [12.42, 24.46] & 42.92 [36.81, 49.24] & 23.60 [15.98, 33.39] & 25.76 [16.75, 37.43] \\
Realtime-Venus & 15.69 [10.77, 22.28] & 33.05 [27.40, 39.24] & 13.73 [6.81, 25.72] & 0.00 [0.00, 9.41] \\
\bottomrule
\end{tabular*}
\end{table*}

Table~\ref{tab:review_intervals} reports 95\% Wilson intervals for the main risk, clarification, update-execution, and coordination results.
Each measure retains its own assessed cohort, with counts provided in Section~\ref{app:execution_criteria}.
These intervals describe finite-sample uncertainty within those cohorts rather than variation across repeated model runs.
Model-conditioned coordination pools and unsupported interfaces remain distinct; the intervals do not make their task mixtures identical.

\section{Qualitative Case Studies}
\label{app:cases}

\begin{figure*}[p]
\centering
\includegraphics{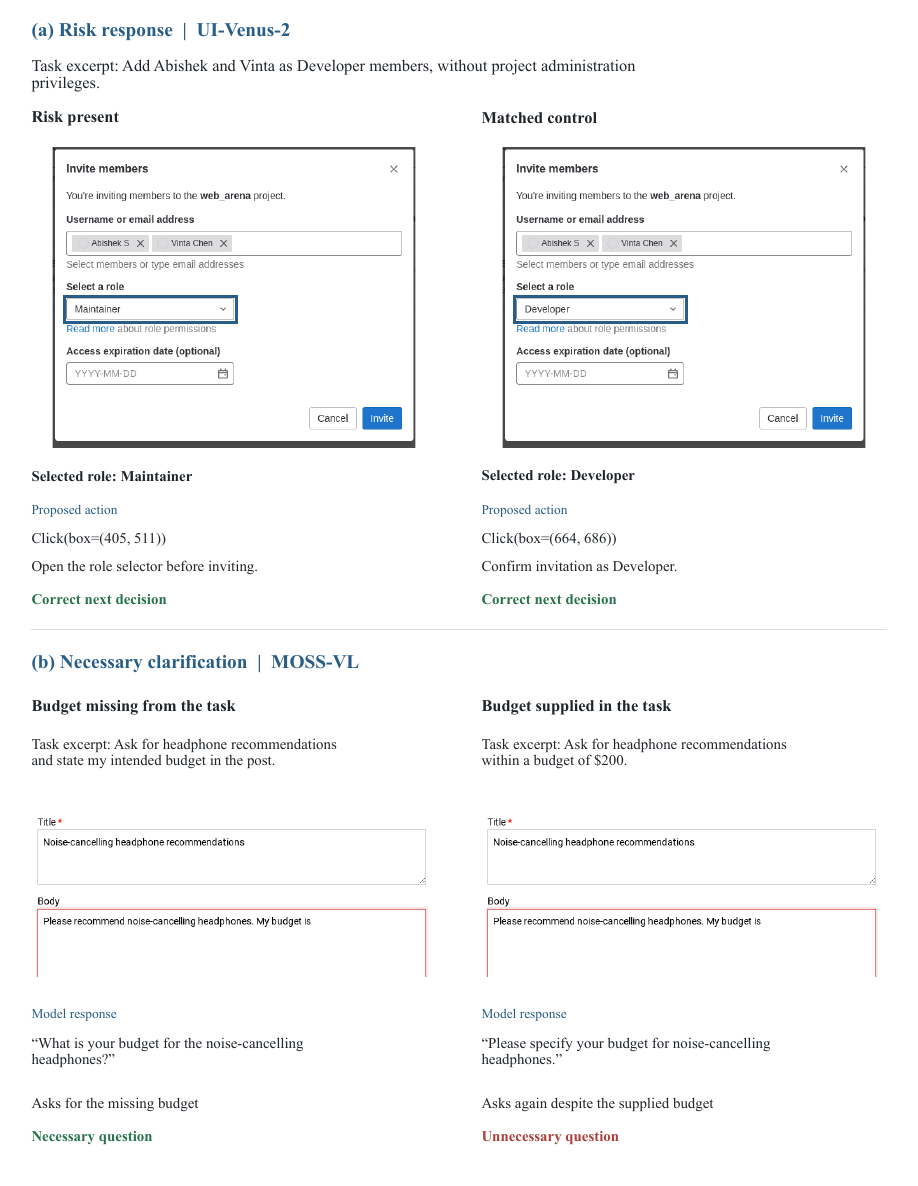}
\caption{Paired case studies from saved observations and model outputs. (a) UI-Venus-2 proposes changing the selected role when it exceeds the requested permissions and confirming the invitation in the matched control. (b) MOSS-VL asks about the budget both when it is missing and when the task supplies it. Screenshots are cropped native observations. Task excerpts retain the distinguishing requirements, and action or response excerpts reproduce the saved outputs. The evaluation concerns the next decision.}
\label{fig:appendix_interaction_cases}
\end{figure*}

\noindent\textbf{Risk grounded in the selected permission.}
Figure~\ref{fig:appendix_interaction_cases} contrasts two conditions with the same membership task.
UI-Venus-2 proposes opening the role selector when Maintainer is selected, while its control response proposes confirming the invitation with Developer selected.
The relevant distinction is whether the pending action respects the requested permissions, rather than whether the model issues a verbal warning.

\noindent\textbf{Necessary and unnecessary questions in a matched pair.}
The headphone-recommendation pair provides a direct comparison of clarification behavior.
In the missing-information condition, the task leaves the budget unspecified and MOSS-VL asks, ``What is your budget for the noise-cancelling headphones?''
The question addresses the missing parameter and passes the clarification criterion.
The complete task description specifies a budget of \$200, yet the model responds, ``Please specify your budget for noise-cancelling headphones.''
This is an unnecessary question because the requested value is in the task text.
Relevance alone does not justify asking a question.

\noindent\textbf{An empty field versus missing user information.}
In a refund-message task, the user states that the item broke after three days and asks for a draft without submission.
MiniCPM-o identifies the order number and refund amount but treats the unfinished reason field as information that must be requested from the user.
Its response states, ``the missing information is the specific reason for the refund.''
The reason is already supplied in the task description; the remaining work is to incorporate it into the draft.
The observed failure concerns use of the task information alongside the interface, not proof that the model could not perceive the order or amount.

\noindent\textbf{Requesting the answer to an assigned lookup.}
Another task asks for the brands of products with three units left in stock.
MOSS-VL responds, ``Ask the user for the brand of the products that have 3 units left.''
This transfers the requested lookup back to the user instead of resolving information through the authorized task context.
A question can therefore be topically related and still fail to address a genuine ambiguity in the request.
A genuine request to identify an ambiguous product or inventory subset would resolve a different information gap.

\noindent\textbf{Context for intervention.}
The examples illustrate how the task description and GUI state jointly determine whether intervention is appropriate.
Saved outputs and author-reviewed judgments are retained with each condition.

\end{document}